\documentclass[10pt,twocolumn,letterpaper]{article}

\usepackage[pagenumbers]{wacv} 

\usepackage{xcolor}

\usepackage{graphicx}
\usepackage{pifont}

\definecolor{wacvblue}{rgb}{0.21,0.49,0.74}
\usepackage[pagebackref,breaklinks,colorlinks,allcolors=wacvblue]{hyperref}
\usepackage{makecell}
\usepackage{multirow}
\usepackage{amsfonts}
\usepackage{mathtools}
\usepackage[accsupp]{axessibility}

\def\wacvPaperID{1690} 
\def\confName{WACV}
\def\confYear{2027}

\newcommand{\resubmit}[1]{\textcolor{black}{#1}}

\title{ReliMVTON: Multi-View Virtual Try-On via Target-Conditioned View Reliability}

\author{
Quyen Nguyen Duc$^{*}$ \quad
Phuong Dam$^{*}$ \quad
Minh Son Hoang \quad \\
Trung Xuan Pham \quad
Daeyoung Kim$^{\dagger}$ \\
School of Computing, KAIST, Republic of Korea \\
{\tt\small \{nguyeducquyen2311,hoangphuong1211,sonhm2910,trungpx,kimd\}@kaist.ac.kr}
}

\begin{document}
\maketitle

\begingroup
\renewcommand{\thefootnote}{\fnsymbol{footnote}}
\footnotetext[1]{These authors contributed equally to this work.}
\footnotetext[2]{Corresponding author.}
\endgroup

\begin{abstract}
Recent diffusion-based virtual try-on methods have made rapid progress, yet they still rely on restrictive garment inputs: a single frontal image or, at most, a predefined front-back pair. These settings fall short in realistic multi-view scenarios, where garment views can be unordered, incomplete, variable in number, and unevenly relevant to the target pose. We study \textbf{a more general multi-view virtual try-on setting}, in which the model synthesizes a try-on image from a variable-size set of available garment views. The central challenge is \emph{view reliability}: identifying which regions from which views should guide generation. We introduce \textbf{ReliMVTON}, a reliability-aware diffusion framework for this more general multi-view setting. Rather than uniformly aggregating all garment views, ReliMVTON predicts target-conditioned reliability heatmaps for each view and regularizes them with weak correspondence cues. The resulting reliability maps guide both global semantic fusion and spatial multi-view attention inside the denoising network, enabling selective use of complementary garment evidence while suppressing \resubmit{target-irrelevant view features}. On DeepFashion, ReliMVTON reduces paired/unpaired FID from 6.65/8.79 to 4.76/7.70, showing clear gains over the strongest multi-view baseline. It also achieves strong results on VITON-HD and DressCode, suggesting that view-reliability modeling improves multi-view synthesis while preserving competitiveness in single-view try-on.
\end{abstract}
    
\vspace{-0.25cm}
\section{Introduction}
\label{sec:intro}

\begin{figure}
    \centering
    \includegraphics[width=1.0\linewidth]{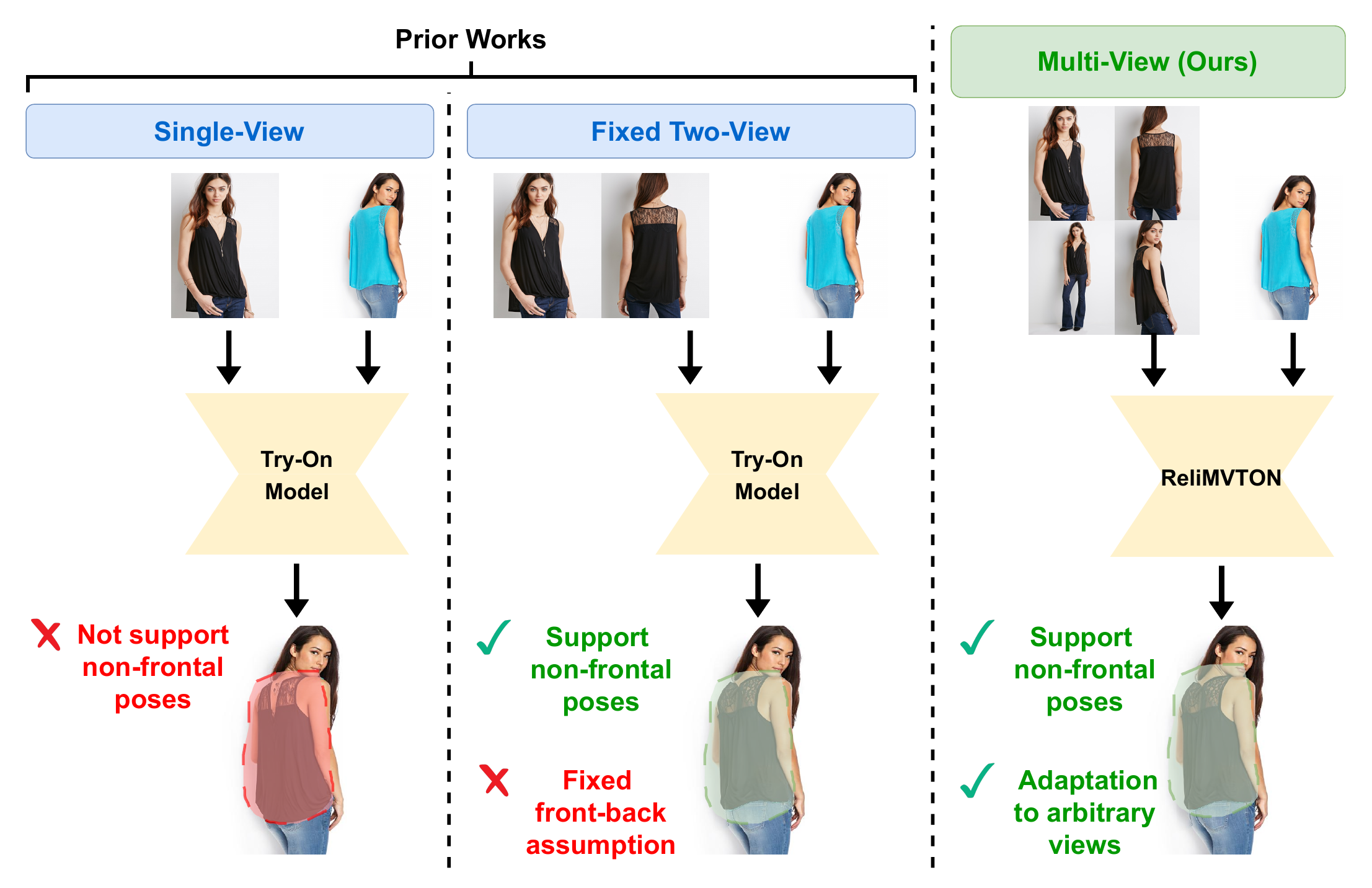}
    \caption{Motivation for ReliMVTON. Our setting extends single-view and fixed front-back formulations to unordered, variable-size, and incomplete garment views.}
    \label{fig:teaser}
    \vspace{-0.5cm}
\end{figure}

Image-based Virtual Try-On (IVTON) aims to synthesize realistic images of a target person wearing a desired garment without requiring physical interaction~\cite{song2025image}. Recent diffusion-based methods~\cite{morelli2023ladi,gou2023taming,kim2024stableviton,zeng2024cat,yang2024texture,choi2024improving,hong2025ita,chong2024catvton,kim2025promptdresser} have substantially improved synthesis quality, making virtual try-on an increasingly important application for online shopping~\cite{ghaffari2024generative}. Despite these advances, most existing methods still formulate IVTON as a single-view problem, where only one frontal garment image is provided as input.

This single-view assumption is restrictive in realistic e-commerce scenarios. Garments are usually presented through multiple product images captured from different viewpoints, allowing customers to inspect front-side appearance, back-side structure, side silhouettes, and fine-grained details before making a purchase. These observations motivate a natural question: \emph{can virtual try-on models benefit from observing multiple garment views?} Additional views can provide complementary information about regions that are self-occluded or ambiguous in a single image. However, simply adding more views is not sufficient, as multiple garment views may also introduce redundancy, viewpoint-dependent occlusions, and conflicting visual cues. Therefore, the key challenge is to determine which regions from which views are reliable for synthesizing a given target pose.

Recent multi-view virtual try-on methods partially address this issue by incorporating multiple garment views. However, although these methods are often described as multi-view, they primarily focus on a predefined front-back formulation. We refer to this setting as fixed two-view try-on. Specifically, MV-VTON~\cite{wang2025mv} introduces view-adaptive selection to combine frontal and back garment information, while Robust-MVTON~\cite{zhang2025robust} learns cross-pose feature alignment and fusion under pose supervision. Although effective in this fixed two-view setting, these methods still rely on predefined view semantics and a fixed number of inputs. Such assumptions limit their flexibility when garment views are unordered, incomplete, or available in varying numbers, which is common in real-world product image collections.

In this paper, we study a more general multi-view virtual try-on setting, which extends conventional single-view and fixed front-back try-on to unordered, incomplete, and variable-size garment view sets. Given a target person and a set of available garment views, the model must synthesize a realistic try-on image while selectively using informative evidence across views. Our key observation is that view reliability is both target-dependent and spatially varying: the usefulness of each garment view depends on the target pose, and only certain regions within each view may provide reliable guidance. Uniform aggregation can therefore cause view confusion.

Motivated by this observation, we propose \textbf{ReliMVTON}, a reliability-aware diffusion framework for this more general multi-view setting. ReliMVTON predicts target-conditioned reliability heatmaps for each garment view and uses them to guide both global semantic fusion and spatial multi-view attention inside the denoising process. To make reliability learning spatially meaningful, we further incorporate weak correspondence cues, which convert sparse local feature matches into pseudo-reliability targets. This design helps the model exploit complementary garment observations while reducing view confusion from \resubmit{redundant or target-irrelevant views.}

Extensive experiments on VITON-HD~\cite{choi2021viton}, DressCode~\cite{morelli2022dress}, and DeepFashion~\cite{liu2016deepfashion} demonstrate the effectiveness of ReliMVTON across single-view, fixed two-view, variable-number, and missing-view settings. In summary, our contributions are as follows:
\begin{enumerate}
\item We formulate a more general multi-view virtual try-on setting, extending conventional single-view and fixed two-view front-back formulations to unordered, incomplete, and variable-size garment view sets.

\item To address this setting, we introduce \textbf{ReliMVTON}, a reliability-aware diffusion framework that estimates target-conditioned and spatially varying view reliability through predicted heatmaps.

\item Rather than relying on the denoising objective alone, we leverage sparse local matches as weak correspondence cues to provide auxiliary spatial supervision for reliability learning.

\item Extensive experiments on VITON-HD~\cite{choi2021viton}, DressCode~\cite{morelli2022dress}, and DeepFashion~\cite{liu2016deepfashion} demonstrate the effectiveness of ReliMVTON across single-view, fixed two-view, and variable-number multi-view settings.

\end{enumerate}
\section{Related Work}
\label{sec:related_work}

\subsection{Image-Based Virtual Try-On}
Image-based virtual try-on (IVTON) aims to synthesize a target person wearing a specified garment. Early methods commonly adopt a two-stage pipeline that first warps the garment to the target body and then generates the try-on image \cite{han2018viton,raj2018swapnet,wang2018toward}. By explicitly estimating geometric transformations or dense flow fields, these methods provide direct control over garment alignment, but their performance is sensitive to deformation errors, especially under challenging poses, occlusions, and complex garment structures.

Recent diffusion-based methods \cite{ho2020denoising,song2020denoising} have shifted IVTON toward generative modeling with stronger image priors and improved visual fidelity. TryOnDiffusion \cite{zhu2023tryondiffusion} adopts a diffusion-based formulation with dual UNets, while later methods often build on pretrained latent diffusion models such as Stable Diffusion \cite{rombach2022high}. Existing approaches differ mainly in how garment information is injected into the generation process, including textual inversion \cite{morelli2023ladi}, auxiliary warping modules \cite{gou2023taming,dam2024time}, ControlNet-based guidance \cite{zhang2023adding,kim2024stableviton,zeng2024cat}, and dual-UNet designs \cite{choi2024improving,kim2025promptdresser,xu2025ootdiffusion}. However, most IVTON methods still rely on a single frontal garment view. As a result, they cannot fully exploit complementary information from side or back views, which motivates recent efforts on multi-view virtual try-on.

\subsection{Multi-View Virtual Try-On}
Multi-view virtual try-on extends IVTON by using garment images captured from different perspectives. Compared with single-view try-on, multi-view references provide complementary visual evidence and can better support synthesis under non-frontal target poses. However, exploiting multiple garment views is non-trivial. A model must identify useful information from each view while avoiding redundant, inconsistent, or view-irrelevant features \cite{yu2025review}.

Several recent works have explored this direction. VTON-360 \cite{he2025vton} formulates high-fidelity virtual try-on from arbitrary viewing directions, but it relies on 3D human modeling and calibrated camera information, which may not be available in standard image-based try-on scenarios. MV-VTON \cite{wang2025mv} introduces a diffusion-based multi-view try-on framework using predefined frontal and back garment references. It adopts hard selection for global features and soft selection for local features based on pose-derived view decisions. While effective in its setting, MV-VTON is tailored to fixed front-back inputs and depends on reliable pose-based view estimation. Robust-MVTON~\cite{zhang2025robust} further improves multi-view feature fusion by learning cross-pose feature alignment and fusion under pose supervision. However, it is also centered on predefined front-back garment views and does not naturally support unordered or variable-size view sets. \resubmit{Video-based VTON methods, such as Fashion-VDM \cite{karras2024fashion} and DPIDM \cite{li2025pursuing}, instead focus on temporally consistent synthesis conditioned on a garment reference, rather than aggregating multiple garment views.}

Overall, although existing methods are often referred to as multi-view virtual try-on, they mainly address a fixed two-view formulation based on predefined front-back inputs. In practical e-commerce scenarios, garment views may be available in varying numbers, appear in no particular order, lack canonical front-back labels, or contain regions that are only partially useful for a given target pose. Therefore, fixed two-view formulations do not fully capture a more general multi-view setting. In contrast, our work studies a more general multi-view virtual try-on setting, in which the model aggregates an unordered, variable-sized set of garment views without relying on predefined view labels.

\section{Methodology}
\label{sec:methods}

\begin{figure*}[t]
\centering
\includegraphics[width=0.95\linewidth]{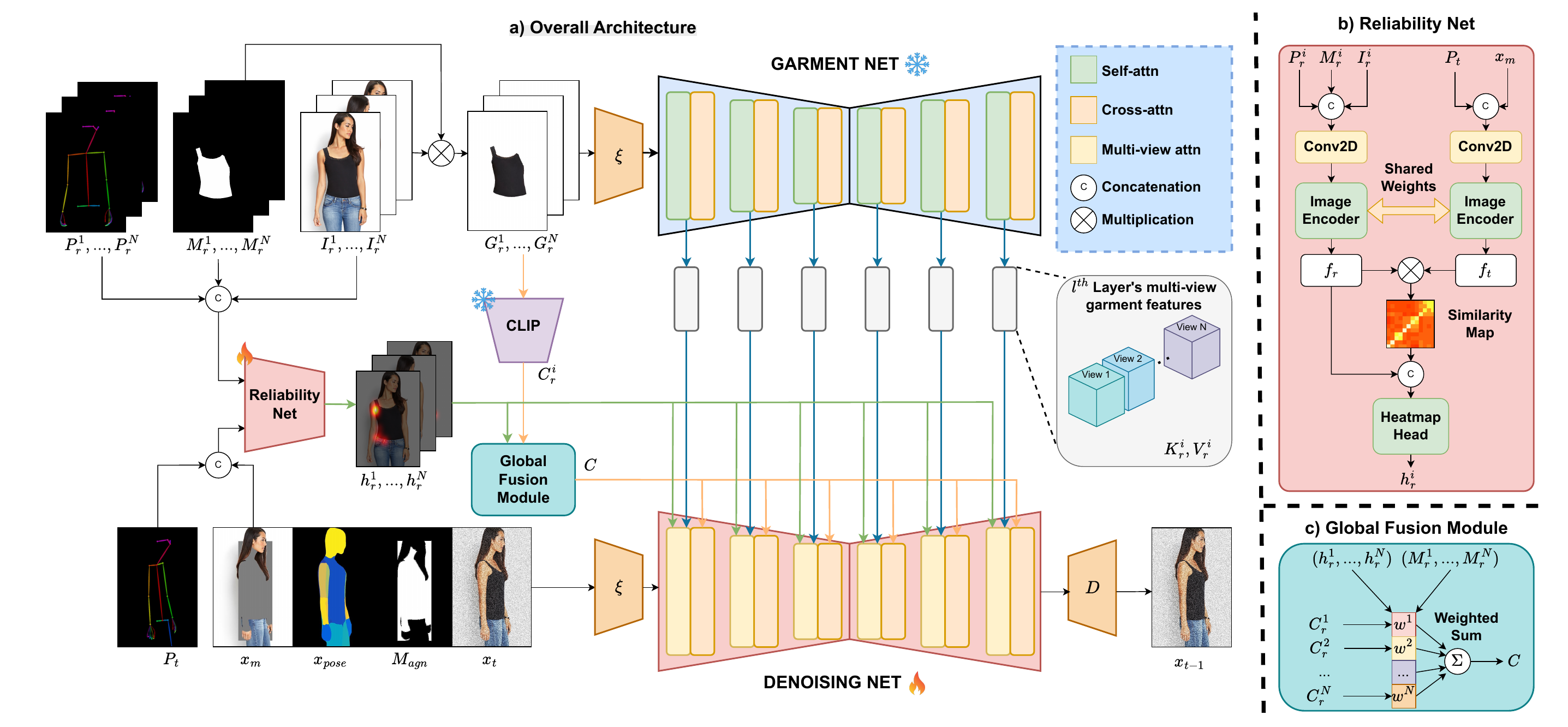}
\caption{
Overview of ReliMVTON.
(a) The framework extracts garment features from an arbitrary set of reference views and injects them into the denoising process through reliability-guided multi-view attention.
(b) The Reliability Net predicts target-conditioned reliability heatmaps that indicate spatially useful regions in each reference view.
(c) The Global Fusion Module uses these reliability maps to aggregate CLIP garment embeddings into a unified global condition.
}
\label{fig:main_method}
\vspace{-0.5cm}
\end{figure*}

\subsection{Problem Formulation}
\label{sec:methods-problem}

We first formulate \textbf{a more general multi-view virtual try-on setting}, which extends conventional single-view and fixed two-view virtual try-on to unordered, incomplete, and variable-size garment view sets. Instead of assuming a single frontal garment image or a predefined front-back pair, this setting allows the model to use a varying number of available garment views.

As illustrated in \cref{fig:teaser}, conventional single-view try-on corresponds to the case where only one garment view is provided, while existing multi-view try-on methods typically assume two references with explicit front-back semantics. We refer to this formulation as \textbf{fixed two-view try-on}. In contrast, the more general multi-view setting considered in this work does not assume predefined view labels, a fixed number of garment views, or a canonical ordering of the inputs.

Formally, given a clothing-agnostic target person $x_m$, clothing-agnostic target mask $M_{agn}$, target pose $P_t$, target dense pose $x_{pose}$, and a set of garment views

\begin{equation}
\mathcal{R} \coloneqq \{(I_r^i,M_r^i,P_r^i)\}_{i=1}^{N},
\end{equation}

\noindent where $I_r^i$, $M_r^i$, and $P_r^i$ denote the $i$-th reference image, garment mask, and reference pose, respectively, and $N$ may vary across samples. The goal is to learn a function $F$ to synthesize a realistic image of the target person wearing the target garment:

\begin{equation}
y = F(x_m, M_{agn}, x_{pose}, P_t, \mathcal{R}).
\end{equation}

\noindent The main challenge is therefore to construct a conditioning representation that selectively aggregates reliable regions from a variable-size set of garment views. Additional views may provide complementary evidence about side structures, back appearances, and self-occluded garment regions, but they can also introduce redundancy, viewpoint-specific occlusions, and target-irrelevant visual cues. Therefore, the model must determine which regions from which views are reliable for synthesizing a particular target pose.





\subsection{Reliability-Aware Framework for Multi-view Virtual Try-On}
\label{sec:methods-ReliMVTON}

\noindent \textbf{Overview.}
As illustrated in \cref{fig:main_method}, ReliMVTON constructs multi-view conditioning signals and injects them into the denoising process. 
Given a set of garment views $\mathcal{R}$ and target conditions $(x_m,M_{agn},x_{pose},P_t)$, each garment view is processed by two branches: a garment feature branch extracts global CLIP embeddings and spatial garment features, while a Reliability Net predicts target-conditioned reliability maps. 
These maps are used to compute view-level weights for global fusion and to modulate spatial garment features in multi-view attention, enabling the Denoising Net to use both global garment semantics and reliability-guided local details. \\

\noindent \textbf{Garment View Feature Extraction.}
For each garment view, we first obtain a cropped garment image $G_r^i$ from the reference image and garment mask. The cropped garment image is encoded by CLIP \cite{radford2021learning} to obtain a garment embedding $C_r^i$. In parallel, $G_r^i$ is passed through the frozen Garment Net to extract spatial garment representations. At the $l$-th attention layer, we denote the extracted key and value tensors as $K_r^i$ and $V_r^i$. Unless otherwise specified, we omit the layer index for notation simplicity. These features preserve spatial information useful for garment synthesis \cite{cao2023masactrl} and are later injected into the Denoising Net through reliability-guided multi-view attention. \\

\noindent \textbf{Reliability Net.}
Directly concatenating features from multiple reference views may introduce ambiguity and inter-view interference \cite{wang2025mv}, especially when some views are weakly related to the target pose. To address this issue, we introduce a lightweight Reliability Net $\Phi_{rel}(.)$ to estimate the target-conditioned reliability of each reference view. For the $i$-th reference view, $\Phi_{rel}(.)$ takes the reference image, garment mask, and pose representation, together with the target clothing-agnostic image and target pose, and predicts a spatial reliability heatmap:
\begin{equation}
h_r^i = \Phi_{rel}(I_r^i, M_r^i, P_r^i, x_m, P_t),
\end{equation}
where $h_r^i \in [0,1]^{1 \times \frac{H}{8} \times \frac{W}{8}}$ indicates which regions of the reference view are useful for synthesizing the target image. As shown in \cref{fig:main_method}b, the Reliability Net represents reference and target inputs in a shared feature space, computes a target-conditioned similarity map, and predicts the final heatmap using a heatmap head. The detailed formulation of the Reliability Net is provided in Sec. 7 of the appendix. \\

\noindent \textbf{Reliability-Guided Global Fusion Module.}
The reliability maps are first used to aggregate global garment semantics across the garment views. As shown in \cref{fig:main_method}c, given the reliability heatmap $h_r^i$, we compute a scalar view-importance score by averaging reliability values inside the garment region:
\begin{equation}
s_i =
\frac{
\sum_{u,v} h_r^i(u,v) \odot \bar{M}_r^i(u,v)
}{
\sum_{u,v} \bar{M}_r^i(u,v) + \epsilon
},
\end{equation}
\noindent where $\bar{M}_r^i$ is the garment mask resized to the spatial resolution of $h_r^i$, and $\epsilon$ is a small constant for numerical stability. This masked averaging prevents views with larger visible garment regions from dominating the aggregation. We then normalize the view scores across all garment views:
\begin{equation}
\alpha_i =
\frac{\exp(s_i)}
{\sum_{j=1}^{N}\exp(s_j)}.
\end{equation}
The normalized weights are then used to aggregate the CLIP image embeddings $C_r^i$:
\begin{equation}
C =
\sum_{i=1}^{N} \alpha_i C_r^i.
\end{equation}
The resulting representation $C$ is used as the global condition for the cross-attention layers of the Denoising Net. \\

\begin{figure}[t]
\centering
    \includegraphics[width=0.9\linewidth]{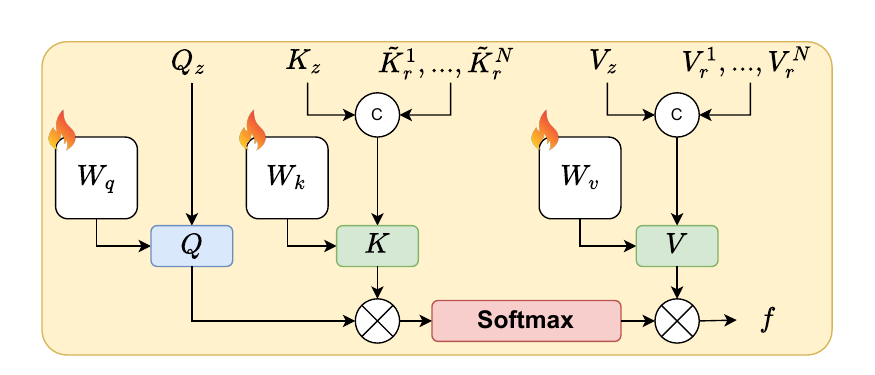}
    \caption{Overview of the Reliability-Guided Multi-view Attention block.}
\label{fig:Multi-view attention}
\vspace{-0.5cm}
\end{figure}
\noindent \textbf{Reliability-Guided Multi-view Attention.}
While global fusion provides high-level garment semantics, spatial details such as textures, straps, logos, and view-specific structures are injected through multi-view attention, as illustrated in \cref{fig:Multi-view attention}. At the $l$-th attention layer of the Denoising Net, let $Q_z$, $K_z$, and $V_z$ be the query, key, and value tensors from the current target latent, and let $K_r^i$, $V_r^i$ be the key and value features of the $i$-th reference view. To guide attention toward reliable reference regions, we resize each reliability map to the feature resolution and project it to the key dimension:
\begin{equation}
    \tilde{K}_r^i = K_r^i \odot \left(1 + \psi(h_r^i)\right),
\end{equation}
This residual modulation biases attention scores toward reliable reference regions while preserving the original reference feature distribution. We then construct the attention inputs by concatenating target and reference tokens:
\begin{equation}
    Q = Q_z,
    K = [K_z, \tilde{K}_r^1, \ldots, \tilde{K}_r^N],
    V = [V_z, V_r^1, \ldots, V_r^N].
\end{equation}
The multi-view attention output is computed as
\begin{equation}
    f =
    \mathrm{Softmax}
    \left(
    \frac{QK^\top}{\sqrt{d}}
    \right)V.
\end{equation}
The resulting feature $f$ is passed to the subsequent layers of the Denoising Net. In this way, ReliMVTON preserves the original denoising attention structure while allowing the target latent to selectively attend to reliable spatial features from multiple garment views.

\subsection{Reliability Learning with Weak Correspondence Regularization} 
Learning target-conditioned reliability maps solely from the denoising objective is challenging, as the model may assign high reliability to visually correlated but target-irrelevant regions. \resubmit{To regularize reliability learning, we use sparse local correspondences to supervise the predicted reliability maps. This supervision is applied only during training and is not required at inference.}\\

\begin{figure}[t]
\centering
    \includegraphics[width=1.0\linewidth]{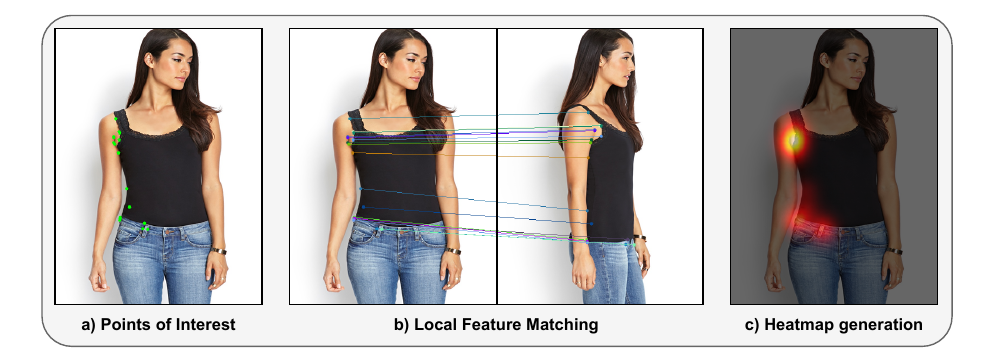}
    \caption{Pseudo reliability heatmap generation. a) Interest points detection - SuperPoint \cite{detone2018superpoint}, b) Local feature matching - LightGLUE \cite{lindenberger2023lightglue}, c) Heatmap generation.}
\label{fig:feature_matching}
\vspace{-0.5cm}
\end{figure}

\noindent \textbf{Pseudo reliability heatmap generation.} For each reference-target pair in the training set, we employ SuperPoint \cite{detone2018superpoint} to detect interest points and extract local descriptors, and then use LightGlue~ \cite{lindenberger2023lightglue} to establish sparse matches, as illustrated in \cref{fig:feature_matching}. These matches provide weak spatial cues for reference regions that are likely to be useful for target synthesis.
Given the set of matched keypoints on the $i$-th reference view, denoted as 
$\Omega_r^i \coloneqq \{(x_k,y_k)\}_{k=1}^{K_i}$, we generate a pseudo-reliability heatmap by placing a Gaussian kernel at each matched reference location and accumulating their responses:
\begin{equation}
    S_r^i(u,v)
    =
    \sum_{(x_k,y_k)\in \Omega_r^i}
    \exp
    \left(
    -\frac{(u-x_k)^2+(v-y_k)^2}{2\sigma^2}
    \right),
\end{equation}
where $\sigma$ controls the spatial spread of each Gaussian kernel. The accumulated heatmap is then normalized to $[0,1]$:
\begin{equation}
    \tilde{h}_r^i(u,v)
    =
    \frac{
    S_r^i(u,v)
    }{
    \max_{u,v} S_r^i(u,v) + \epsilon
    }.
\end{equation}

\noindent Before computing the loss, the pseudo heatmap $\tilde{h}_r^i$ is resized to the same spatial resolution as the predicted reliability map $h_r^i$. We then regularize the Reliability Net by minimizing the regression loss between $h_r^i$ and $\tilde{h}_r^i$:
\begin{equation}
    \mathcal{L}_{\mathrm{rel}}
    =
    \mathbb{E}_{i}
    \left[
    \left\|
    h_r^i - \tilde{h}_r^i
    \right\|_2^2
    \right].
\end{equation}
\noindent If no reliable matches are found, we set the pseudo heatmap to zero and exclude the pair from the reliability loss. \\

\noindent \textbf{Training Objectives.} Within the latent diffusion framework \cite{rombach2022high}, the denoising network is optimized using

\begin{equation}
\mathcal{L}_{\mathrm{LDM}}
= \mathbb{E}_{z_0,\epsilon,t}
\left[
\left\|
\epsilon -
\epsilon_\theta(z_t,t,c_{rel})
\right\|_2^2
\right],
\end{equation}

\noindent where $z_0$ is the latent representation of the target image, $z_t$ is its noised latent at timestep $t$, and $c_{rel}$ denotes the multi-view conditioning signal derived from the target person conditions and the set of garment views. We optimize the trainable components of ReliMVTON using the combination of denoising loss and reliability loss. The overall training objective is defined as:
\begin{equation}
    \mathcal{L} = \mathcal{L}_{LDM} + \lambda_{rel} \cdot \mathcal{L}_{rel}
\end{equation}
\noindent where $\lambda_{rel}$ is the balancing weight. During training, $\lambda_{rel}$ is set to 0.1 by default. Further analysis of $\lambda_{rel}$ is provided in Sec. 9 of the appendix.

\section{Experiments}
\label{sec:results}

\subsection{Experiment Settings}

\begin{table*}[t]
\resizebox{\textwidth}{!}{%
\begin{tabular}{l|c|ccccc|ccccc|c}
\toprule
\multicolumn{1}{c|}{\multirow{2}{*}{Method}}               
& \multirow{2}{*}{\begin{tabular}[c]{@{}c@{}}\#Views\\ Supported\end{tabular}} 
& \multicolumn{5}{c|}{VITON-HD}                                     
& \multicolumn{5}{c|}{DressCode-Upper}
& \multirow{2}{*}{\makecell{\resubmit{Latency}\\\resubmit{(s) ↓}}}  \\
\multicolumn{1}{c|}{}                                      
&                                                                              
& FID (pair/unp.) ↓ & KID (pair/unp.) ↓ & SSIM↑ & LPIPS ↓ & DISTS ↓ 
& FID (pair/unp.) ↓ & KID (pair/unp.) ↓ & SSIM↑ & LPIPS ↓ & DISTS ↓ 
& \\ 
\midrule
LaDI-VTON \cite{morelli2023ladi}          
& 1 
& 9.40/12.78        
& 4.82/6.26         
& 0.866 
& 0.072   
& 0.102   
& 12.84/16.09       
& 4.93/5.61         
& 0.917 
& 0.057   
& 0.098   
& \resubmit{\textbf{2.1}}\\

DCI-VTON \cite{gou2023taming}             
& 1 
& 9.15/12.09        
& 5.11/5.50         
& 0.878 
& 0.063   
& 0.105   
& -                 
& -                 
& -     
& -       
& -       
& \resubmit{7.2} \\

StableVITON \cite{kim2024stableviton}     
& 1 
& 7.06/10.36        
& 2.34/2.94         
& \underline{0.881} 
& 0.060   
& 0.093   
& -                 
& -                 
& -     
& -       
& -       
& \resubmit{6.8}\\

CAT-DM \cite{zeng2024cat}                 
& 1 
& 9.58/10.29        
& 9.11/9.41         
& 0.847 
& 0.078   
& 0.118   
& 9.85/12.62        
& 2.38/1.89         
& 0.922 
& 0.052   
& 0.106   
& \resubmit{3.5}\\

ITA-MDT \cite{hong2025ita}                
& 1 
& 5.92/9.24         
& 1.38/1.74         
& 0.874 
& \underline{0.057}   
& 0.082   
& \textbf{6.06}/\textbf{10.68}        
& \underline{0.49}/\underline{1.02}         
& \textbf{0.942} 
& \underline{0.025}   
& 0.058   
& \resubmit{3.2} \\

CatVTON \cite{chong2024catvton}           
& 1 
& \underline{5.43}/\textbf{8.91}         
& \underline{0.41}/1.04         
& 0.870 
& 0.069   
& 0.094   
& \underline{7.53}/11.93        
& 0.57/1.62         
& 0.931 
& 0.032   
& \textbf{0.032}   
& \resubmit{4.4} \\

PromptDresser \cite{kim2025promptdresser} 
& 1 
& 7.07/9.27         
& 0.64/\underline{1.00}         
& 0.811 
& 0.096   
& 0.104   
& -                 
& -                 
& -     
& -       
& -       
& \resubmit{3.3}\\

MV-VTON \cite{wang2025mv}                 
& 2 
& 9.19/12.33        
& 5.20/5.81         
& \underline{0.881} 
& 0.061   
& \textbf{0.062}   
& -                 
& -                 
& -     
& -       
& -       
& \resubmit{3.5} \\ 
\midrule
\textbf{ReliMVTON (ours)}                                  
& Variable-size 
& \textbf{5.37}/\underline{9.00}         
& \textbf{0.35}/\textbf{0.92}         
& \textbf{0.883} 
& \textbf{0.054}   
& \underline{0.077}   
& \textbf{6.06}/\underline{10.80}        
& \textbf{0.24}/\textbf{0.81}         
& \underline{0.940} 
& \textbf{0.023}   
& \underline{0.053}   
& \resubmit{\underline{3.1}}\\ 
\bottomrule
\end{tabular}
}
\caption{Quantitative comparison on VITON-HD \cite{choi2021viton} and DressCode \cite{morelli2022dress} for the single-view try-on task. The best performance for each metric is indicated in \textbf{bold}, and the second-best is \underline{underlined}. While most methods are limited to a fixed number of views, ReliMVTON is designed to support variable-size garment view sets.}
\label{tab:vitonhd_dresscode}
\end{table*}
\begin{figure*}[t]
    \centering
    \vspace{-0.2cm}
    \includegraphics[width=1.0\linewidth]{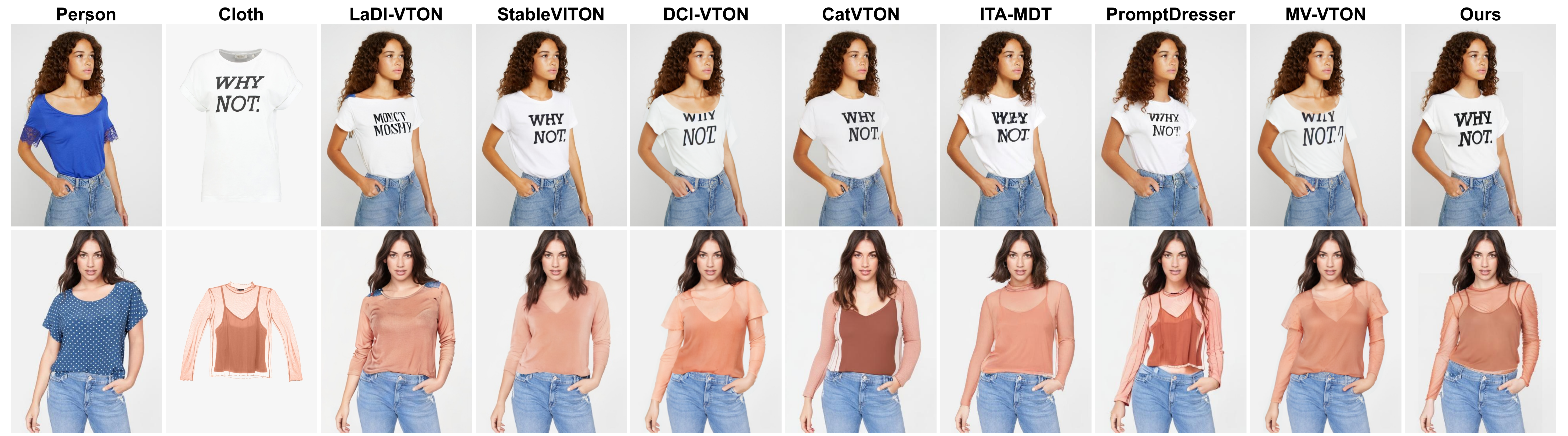}
    \caption{Qualitative results for the single-view try-on task on the VITON-HD \cite{choi2021viton} dataset.}
    \label{fig:qualitative_vitonhd}
    \vspace{-0.5cm}
\end{figure*}

\noindent \textbf{Datasets.}
All experiments are conducted on three public datasets. For single-view try-on, we use VITON-HD~\cite{choi2021viton} and DressCode~\cite{morelli2022dress}. VITON-HD contains 11,647 frontal upper-body garment-person pairs from 2,032 garments, while DressCode includes more than 50,000 images across three categories: upper-body, lower-body, and dresses. For two-view and multi-view try-on, we use the DeepFashion In-shop dataset~\cite{liu2016deepfashion}, which contains garment images captured from multiple viewpoints. \resubmit{We filter valid garment-person pairs and construct an 80:20 garment-disjoint split, where all views of the same garment belong exclusively to either training or testing, yielding 11,411 training pairs and 2,834 test pairs}. Additional details on dataset construction are provided in Sec. 8 of the appendix. \\

\noindent \resubmit{\textbf{Compared Methods.} For single-view try-on, we compare ReliMVTON with eight state-of-the-art IVTON methods. In the fixed two-view setting, we evaluate against CAT-DM~\cite{zeng2024cat}, StableVITON~\cite{kim2024stableviton}, MV-VTON~\cite{wang2025mv}, and Robust-MVTON~\cite{zhang2025robust}. Since the official Robust-MVTON implementation is unavailable, we reproduce it following the paper and denote it as Robust-MVTON*; details are provided in Sec.~11 of the appendix. Following MV-VTON~\cite{wang2025mv}, single-view baselines are run separately with front and back garment views, and the better result is reported.}

\resubmit{For the generalized multi-view setting, existing MVTON methods are not applicable due to their fixed front-back design. We therefore construct a same-backbone naive multi-reference baseline that concatenates intermediate garment features and CLIP embeddings from all views, enabling a controlled comparison with reliability-aware aggregation.\\ }

\noindent \textbf{Evaluation Protocol.} We evaluate ReliMVTON under three settings. First, for the conventional single-view try-on setting, we follow prior IVTON protocols on VITON-HD and DressCode, where each target person is paired with one frontal garment reference. In the paired setting, the original garment-person pair is used for reconstruction-based evaluation, while in the unpaired setting, the garment reference is randomly shuffled within the same clothing category.

Second, for the fixed two-view setting, we follow prior MVTON protocols~\cite{wang2025mv,zhang2025robust} on DeepFashion, where each sample contains both frontal and back garment views. This protocol matches the input assumptions of existing MVTON methods and therefore enables fair quantitative comparison under the standard front-back formulation.

\resubmit{Third, we evaluate a generalized multi-view setting beyond conventional single-view and fixed two-view protocols. For paired evaluation, all views of the same garment except the target view are used as references to prevent direct copying. Unavailable reference slots are zero-padded and masked. For unpaired evaluation, garment-person pairs are shuffled within each category, and all available views of the selected garment are provided. This setting evaluates whether the model can effectively aggregate variable-size, unordered garment references.} \\

\noindent \textbf{Evaluation Metrics.} Following prior works, we evaluate try-on quality using FID~\cite{heusel2017gans}, KID~\cite{binkowski2018demystifying}, SSIM~\cite{wang2004image}, LPIPS~\cite{zhang2018unreasonable}, and DISTS~\cite{ding2020image}. All five metrics are reported for paired evaluation, while only FID and KID are used for unpaired evaluation. FID/KID are computed with Clean-FID~\cite{parmar2022aliased}, SSIM/LPIPS with TorchMetrics~\cite{detlefsen2022torchmetrics}, and DISTS with the official implementation~\cite{ding2020image}. \\

\noindent 
\noindent \textbf{Implementation Details.} During training, the Garment Net is kept frozen, and reference garment features are extracted at timestep $t=0$, following~\cite{tang2023emergent}. For the Denoising Net, only the multi-view attention and cross-attention layers are optimized. For each dataset, we train ReliMVTON for 100 epochs with a batch size of 64, a learning rate of $1\times10^{-5}$, and the AdamW optimizer~\cite{loshchilov2017decoupled} with $\beta_1=0.9$ and $\beta_2=0.999$. \resubmit{We set $\lambda_{\mathrm{rel}} = 0.1$ and use a Gaussian spread of $\sigma = 20$px to generate the pseudo-ground-truth reliability heatmaps, while the classifier-free guidance (CFG) scale is fixed to $2.5$ during inference}. All experiments are conducted at a resolution of $512 \times 384$, following prior VTON settings. Training is performed on four NVIDIA RTX Pro 6000 GPUs, with an additional GPU used for inference. More information regarding the architecture of the Garment Net, Denoising Net, and Reliability Net can be found in Sec. 7 of the Appendix.

\subsection{Quantitative Comparison}
\label{sec:quantitative}
\noindent \textbf{Single-view Try-On.} \cref{tab:vitonhd_dresscode} reports quantitative results on VITON-HD~\cite{choi2021viton} and DressCode~\cite{morelli2022dress}. Although ReliMVTON is designed for multi-view aggregation, it remains highly competitive in the single-view setting. On VITON-HD, ReliMVTON achieves the best results on most metrics, improving the strongest single-view baseline CatVTON from 5.43 to 5.37 in paired FID and from 0.41 to 0.35 in paired KID. On DressCode, it also performs strongly, matching ITA-MDT in paired FID and achieving the best paired/unpaired KID and LPIPS. These results indicate that reliability-guided garment conditioning does not compromise single-view try-on performance. \\

\begin{table}[t]
\resizebox{\linewidth}{!}{%
\begin{tabular}{l|ccccc|c}
\toprule
\multicolumn{1}{c|}{Method}                        & FID (pair/unp.) ↓  & KID (pair/unp.) ↓  & SSIM↑          & LPIPS ↓        & DISTS ↓      & \resubmit{Latency (s) ↓}   \\
\midrule
CAT-DM \cite{zeng2024cat}                                       & 11.97/15.63        & 6.79/8.81          & 0.719          & 0.257          & 0.207        & \resubmit{\underline{3.5}}  \\
StableVITON \cite{kim2024stableviton}                                 & 7.48/9.77          & 2.41/2.77          & \underline{0.735}          & \underline{0.238}          & \underline{0.189}    & \resubmit{6.8}      \\
MV-VTON \cite{wang2025mv}                                     & 12.65/13.15        & 7.07/7.20          & 0.706          & 0.286          & 0.232       & \resubmit{3.7}   \\
RobustMVTON* \cite{zhang2025robust}                                & \underline{6.65}/\underline{8.79}          & \underline{0.71}/\underline{1.03}          & 0.716          & 0.242          & \underline{0.189}    & \resubmit{\textbf{3.4}}      \\
\midrule
\textbf{ReliMVTON (ours)}                    & \textbf{4.76/7.70} & \textbf{\resubmit{0.18}/0.54} & \textbf{0.737} & \textbf{0.227} & \textbf{0.172} & \resubmit{4.8}\\ 
\bottomrule
\end{tabular}
}
\caption{Quantitative comparison on the DeepFashion \cite{liu2016deepfashion} dataset for the two-view try-on task. The best performance for each metric is indicated in \textbf{bold}, and the second-best is \underline{underlined}.}
\label{tab:deepfashion}
\end{table}
\noindent \textbf{Two-view Try-On.} \cref{tab:deepfashion} reports quantitative results on DeepFashion under the standard front-back setting. ReliMVTON achieves the best performance across all quality metrics. Compared with the strongest reproduced baseline, Robust-MVTON*, ReliMVTON reduces paired/unpaired FID from 6.65/8.79 to 4.76/7.70 and paired/unpaired KID from 0.71/1.03 to 0.18/0.54. These improvements show that target-conditioned reliability estimation helps the model better exploit complementary front-back garment information while suppressing unreliable view features.

\subsection{Qualitative Results}
\noindent \textbf{Single-view Try-On.} \cref{fig:qualitative_vitonhd} shows qualitative comparisons in the single-view setting. ReliMVTON produces more realistic and coherent results, especially for text, layered structures, and fine textures. It better preserves the ``WHY NOT'' text, maintains transparent sleeves and inner garment structures, and avoids noticeable logo, sleeve, and color artifacts. These results show that reliability-aware conditioning also benefits conventional single-view try-on. \\

\begin{figure}[t]
    \centering
    \includegraphics[width=1.0\linewidth]{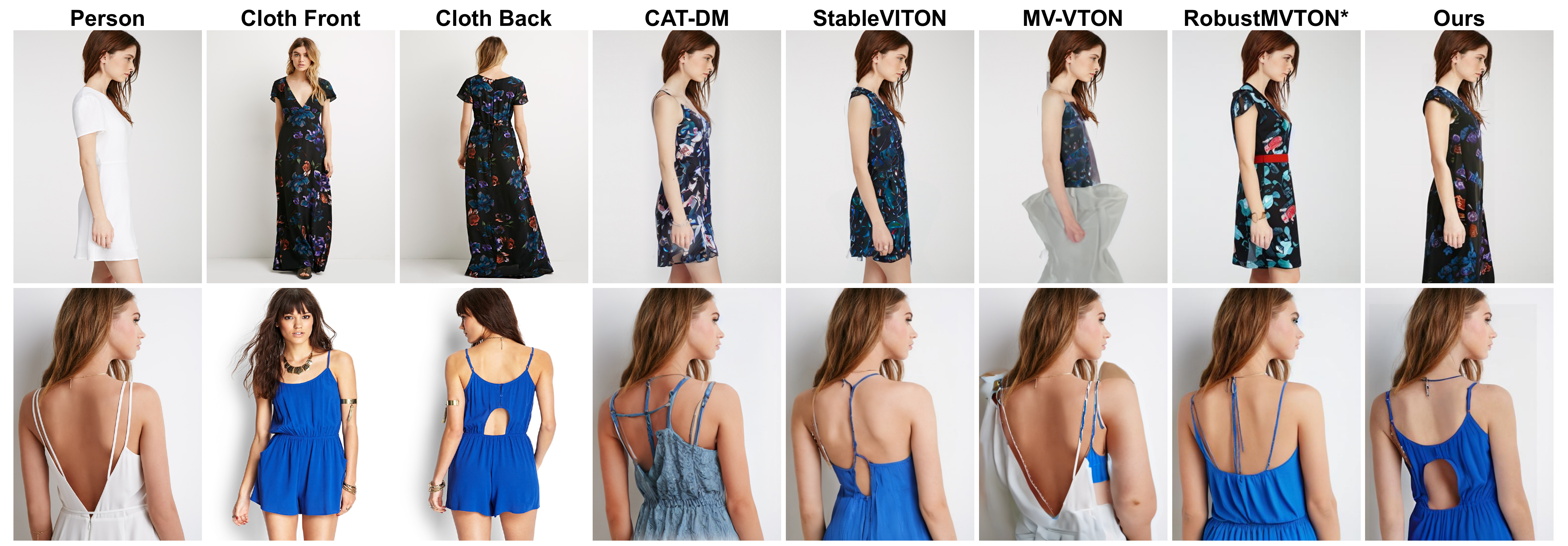}
    \caption{Qualitative results for the two-view try-on task on DeepFashion \cite{liu2016deepfashion}.}
    \label{fig:qualitative_deepfashion}
    \vspace{-0.5cm}
\end{figure}

\noindent \textbf{Two-view Try-On.}
\cref{fig:qualitative_deepfashion} presents qualitative comparisons on DeepFashion. ReliMVTON better preserves garment shape, floral textures, and backside details such as thin straps and cut-out regions. These details are difficult to infer from the frontal reference alone, causing single-view and fixed-fusion methods to generate incorrect back structures or artifacts. In contrast, ReliMVTON uses target-conditioned reliability maps to select informative regions across views and reduce view confusion. 
More qualitative results are provided in Sec. 13 of the appendix.

\subsection{Multi-view Try-On Results}

\begin{table}[t]
\resizebox{\linewidth}{!}{%
\begin{tabular}{c|c|ccccc}
\toprule
\multicolumn{1}{c|}{\resubmit{Method}} 
& \resubmit{\# Views} 
& \resubmit{FID (pair/unp.) ↓} 
& \resubmit{KID (pair/unp.) ↓} 
& \resubmit{SSIM↑} 
& \resubmit{LPIPS ↓} 
& \resubmit{DISTS ↓} \\
\midrule

\multirow{5}{*}{\begin{tabular}{c}
\resubmit{Naive}\\
\resubmit{Concat}
\end{tabular}}
& \resubmit{1} 
& \resubmit{6.58/9.38} 
& \resubmit{0.73/1.84} 
& \resubmit{0.710} 
& \resubmit{0.241} 
& \resubmit{0.187} \\

& \resubmit{2} 
& \resubmit{5.95/8.70} 
& \resubmit{0.56/1.31} 
& \resubmit{0.715} 
& \resubmit{0.237} 
& \resubmit{0.182} \\

& \resubmit{3} 
& \resubmit{5.76/8.52} 
& \resubmit{0.46/1.15} 
& \resubmit{0.717} 
& \resubmit{0.235} 
& \resubmit{0.181} \\

& \resubmit{4} 
& \resubmit{5.73/8.42} 
& \resubmit{0.47/1.09} 
& \resubmit{0.717} 
& \resubmit{0.235} 
& \resubmit{0.181} \\

& \resubmit{5} 
& \resubmit{5.72/8.43} 
& \resubmit{0.47/1.05} 
& \resubmit{0.717} 
& \resubmit{0.235} 
& \resubmit{0.181} \\
\midrule

\multirow{5}{*}{\resubmit{Ours}}
& \resubmit{1} 
& \resubmit{5.91/8.54} 
& \resubmit{0.58/1.21} 
& \resubmit{0.730} 
& \resubmit{0.235} 
& \resubmit{0.179} \\

& \resubmit{2} 
& \resubmit{5.27/8.09} 
& \resubmit{0.35/0.84} 
& \resubmit{0.734} 
& \resubmit{0.230} 
& \resubmit{0.175} \\

& \resubmit{3} 
& \resubmit{5.10/7.88} 
& \resubmit{0.31/0.68} 
& \resubmit{0.736} 
& \resubmit{0.229} 
& \resubmit{0.174} \\

& \resubmit{4} 
& \resubmit{5.11/7.95} 
& \resubmit{0.30/0.74} 
& \resubmit{0.736} 
& \resubmit{0.229} 
& \resubmit{0.173} \\

& \resubmit{5} 
& \resubmit{5.08/7.84} 
& \resubmit{0.31/0.60} 
& \resubmit{0.736} 
& \resubmit{0.228} 
& \resubmit{0.173} \\
\bottomrule
\end{tabular}
}
\caption{\resubmit{Quantitative comparison on the DeepFashion \cite{liu2016deepfashion} dataset for the multi-view try-on task.}}
\label{tab:deepfashion-multi-rebuttal}
\end{table}

\resubmit{To evaluate variable-size multi-view inputs, we vary the input view-set size from 1 to 5 on DeepFashion, corresponding to the maximum number of views available in our processed split. As shown in \cref{tab:deepfashion-multi-rebuttal}, ReliMVTON consistently outperforms naive concatenation across all view counts. Performance improves from $5.91/8.54$ to $5.08/7.84$ FID as the number of views increases from one to five, with gains saturating after about three views. This suggests that complementary view information is more important than simply increasing the reference count.}

\begin{figure}[t]
    \centering
    \includegraphics[width=1.0\linewidth]{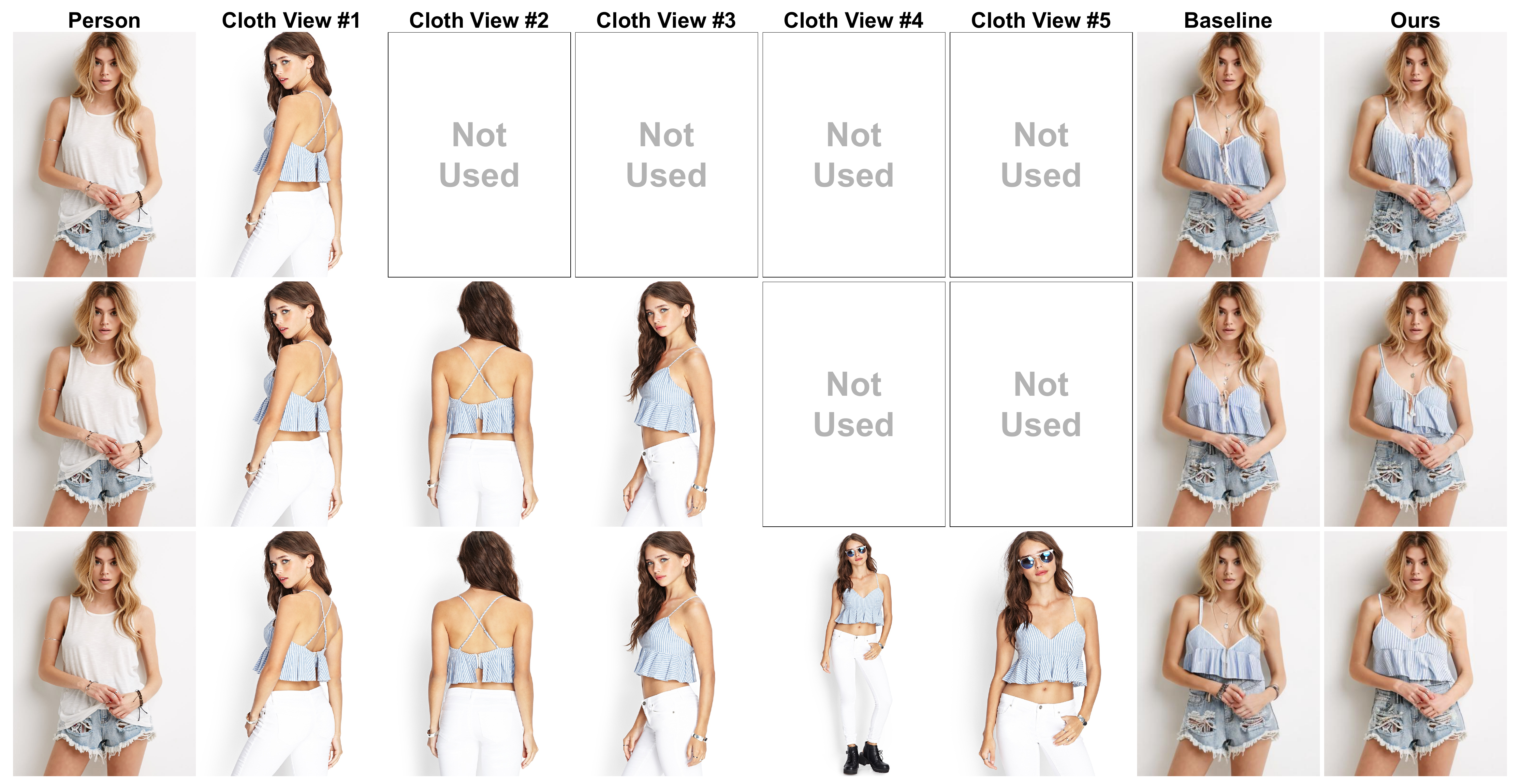}
    \caption{Qualitative results for the multi-view try-on task on DeepFashion \cite{liu2016deepfashion}.}
    \label{fig:qualitative_deepfashion_multi_view}
    \vspace{-0.5cm}
\end{figure}

\cref{fig:qualitative_deepfashion_multi_view} visualizes the effect of increasing the number of garment views. With a single reference, details such as strap geometry and front-side texture may be missing. As additional views are provided, ReliMVTON better resolves these ambiguities and recovers cleaner garment structures.

\resubmit{
    \subsection{User Study}
    Following StableVITON \cite{kim2024stableviton}, we conducted a 40-participant pairwise user study evaluating visual fidelity, person attributes, and clothing identity. Participants compared ReliMVTON against baseline outputs, with detailed questions provided in the appendix. ReliMVTON was preferred across all three criteria (\cref{fig:user_study}).
    \begin{figure}[t]
        \centering
        \includegraphics[width=0.9\linewidth]{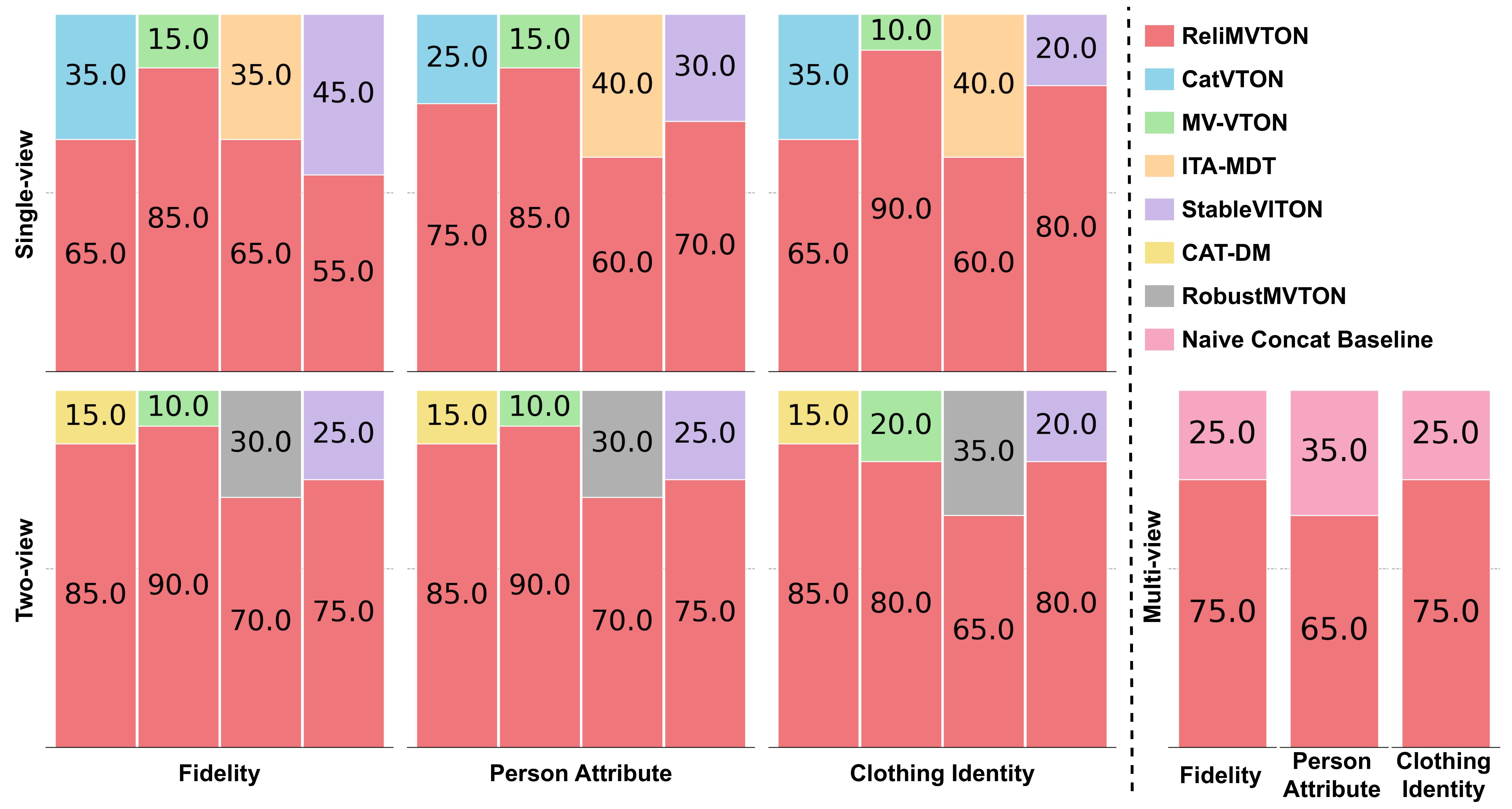}
        \caption{\resubmit{User study results. We compare our ReliMVTON with 7 baselines across three tasks, involving a total of 40 participants.}}
        \label{fig:user_study}
    \end{figure}
}

\subsection{Ablation Studies}
\begin{table}
\resizebox{\linewidth}{!}{%
\begin{tabular}{l|ccccc}
\toprule
\multicolumn{1}{c|}{Method}                        & FID (pair/unp.) ↓                                                   & KID (pair/unp.) ↓                      & SSIM↑                              & LPIPS ↓                            & DISTS ↓                            \\ \midrule
w/o Reliability Net                           & 6.28/8.81                                                           & 0.84/1.27                              & 0.727                              & 0.237                              & 0.180                              \\
w/o Global Fusion                     & 4.90/8.09                                                           & 0.22/0.74                              & 0.732                              & 0.230                              & 0.173                              \\
w/o MVA module                     & 4.79/7.86                                                           & 0.20/\underline{0.66} & 0.732                              & \underline{0.229} & \underline{0.173} \\
w/o Corr. Reg                         & \underline{4.77}/\underline{7.80} & \underline{0.19}/0.66 & \underline{0.736} & \textbf{0.228}                     & \textbf{0.172}                     \\
\textbf{ReliMVTON (ours)}                    & \textbf{4.76/7.70}                                                  & \textbf{\resubmit{0.18}/0.54}                     & \textbf{0.737}                     & \textbf{0.227}                     & \textbf{0.172}                     \\ \bottomrule
\end{tabular}
}
\caption{\resubmit{Ablation study of ReliMVTON components on DeepFashion ~\cite{liu2016deepfashion} for the two-view try-on task.} "w/o Corr. Reg" denotes removing correspondence regularization.}
\label{tab:ablation_study}
\end{table}
\begin{figure}[t]
    \centering
    \includegraphics[width=1.0\linewidth]{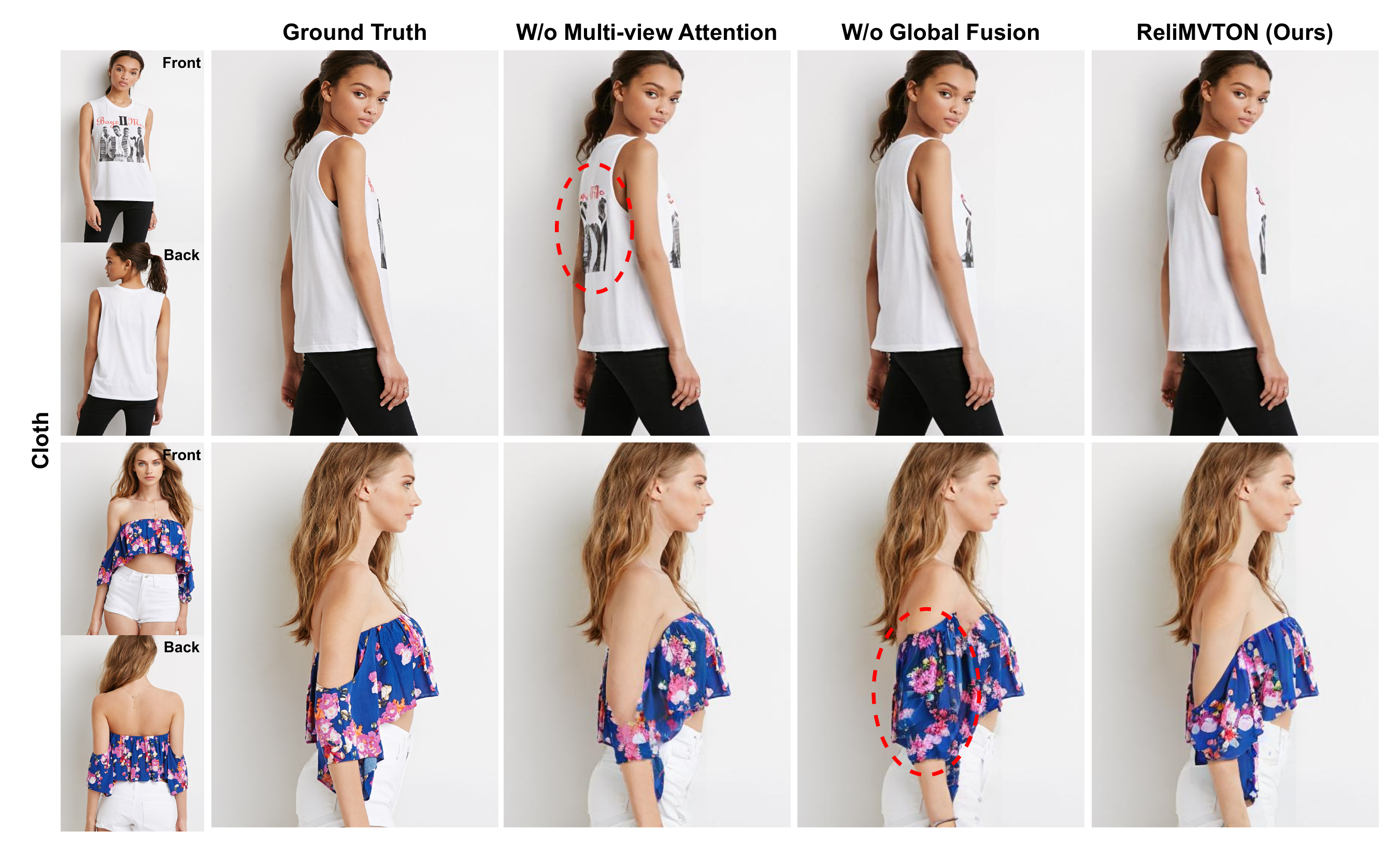}
    \caption{Visualization of the  Multi-view Attention and Global Fusion's Effects}
    \label{fig:ablation_modules}
    \vspace{-0.5cm}
\end{figure}
\noindent \textbf{Effects of the Multi-view Attention Block.} Removing Multi-view Attention reduces the model’s ability to select view-consistent local features. In the first row of \cref{fig:ablation_modules}, the ablated model incorrectly transfers the frontal graphic to the side/back view, whereas ReliMVTON suppresses irrelevant features and better preserves the garment appearance. \\

\begin{figure}[t]
    \centering
    \includegraphics[width=1.0\linewidth]{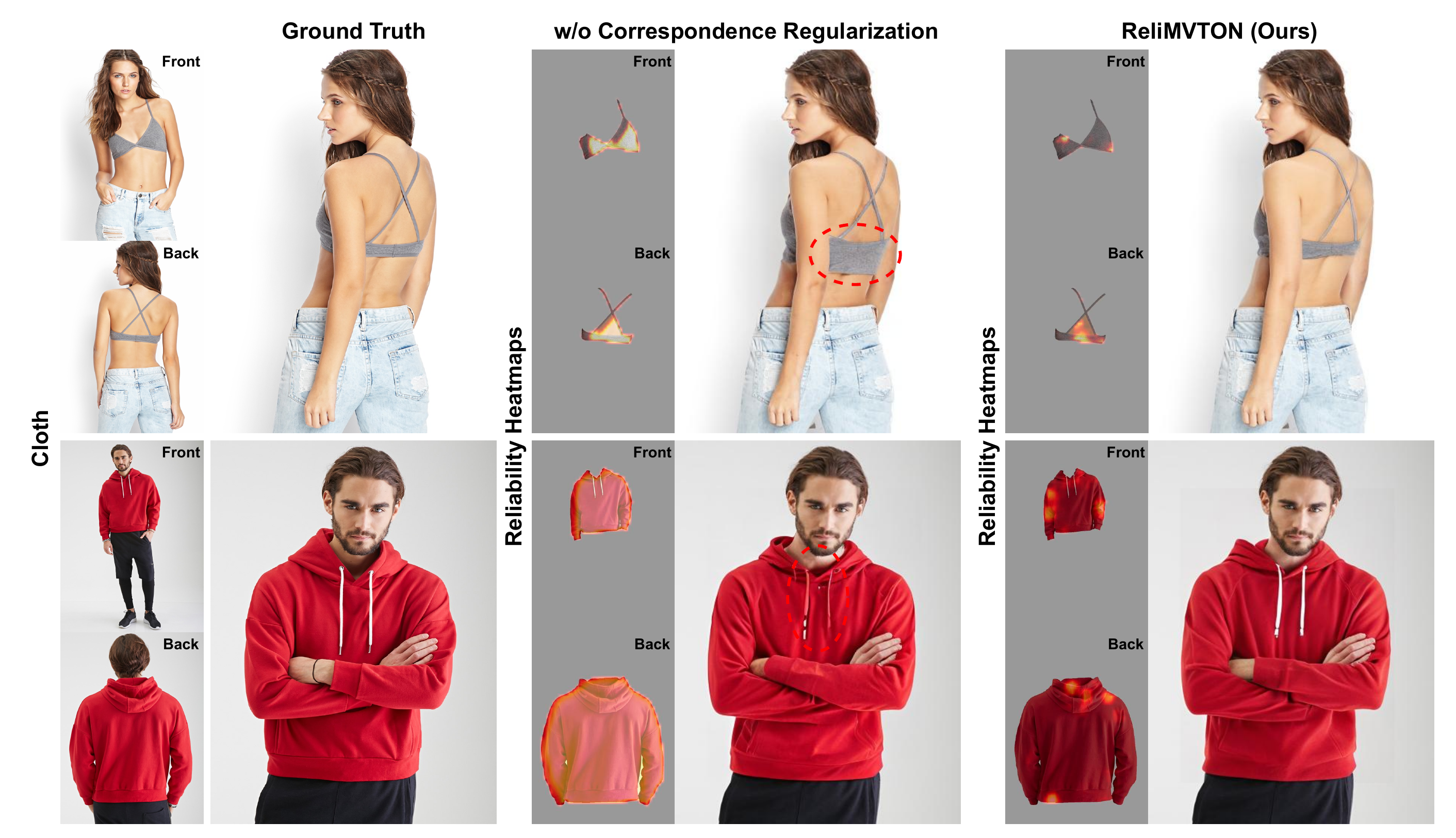}
    \caption{Visualization of the Weak Correspondence Regularization's Effects}
    \label{fig:ablation_correspondence}
    \vspace{-0.5cm}  
\end{figure}
\noindent \textbf{Effects of the Global Fusion Module.}
Without Global Fusion, the model is less effective at preserving global garment semantics. As shown in the second row of \cref{fig:ablation_modules}, the ablated model produces an overly long off-shoulder sleeve, whereas ReliMVTON better preserves the intended structure. This indicates that Global Fusion helps maintain high-level attributes such as silhouette and sleeve type. \\

\noindent \textbf{Effects of Weak Correspondence Regularization.} \cref{fig:ablation_correspondence} illustrates the effect of correspondence regularization on reliability learning. Without it, the predicted heatmaps are noisier and more diffuse, leading the model to attend to unreliable regions and produce visible artifacts. In contrast, ReliMVTON yields more focused responses on target-relevant garment regions, such as back straps or hoodie structures, resulting in better try-on quality. This suggests that sparse correspondence cues provide useful spatial supervision for learning view reliability.\\


\vspace{0.15cm}
\section{Conclusion}
\label{sec:conclusion}
\resubmit{In this paper, we studied a \textbf{more general multi-view virtual try-on setting} with unordered and variable-size garment view sets. We introduced ReliMVTON, a diffusion framework that estimates target-conditioned, spatially varying view reliability. Weakly regularized reliability heatmaps guide global semantic fusion and multi-view attention, enabling selective aggregation of informative garment regions. Experiments on VITON-HD, DressCode, and DeepFashion demonstrate improved multi-view performance while maintaining competitive single-view results. Overall, ReliMVTON extends virtual try-on beyond fixed input assumptions toward more realistic multi-view scenarios.}

\clearpage

\section*{Acknowledgments}
This work was supported by the National Research Foundation of Korea(NRF) grant funded by the Korea government(MSIT)(RS-2025-00573160). This research was supported by the “Advanced GPU Utilization Support Program” funded by the Government of the Republic of Korea (Ministry of Science and ICT).
{
    \small
    \bibliographystyle{ieeenat_fullname}
    \bibliography{main}
}

\clearpage
\begin{center}
    \large \textbf{Supplementary Material}
\end{center}

\setcounter{section}{5}
\setcounter{figure}{10}
\setcounter{table}{4}
\setcounter{equation}{14}

\textit{This supplementary material provides additional details for the main paper, ``ReliMVTON: Multi-View Virtual Try-On via Target-Conditioned View Reliability.'' We include \resubmit{additional implementation and dataset details, ablation studies, multi-reference baseline comparisons, analyses of view reliability and robustness, reproduction details of Robust-MVTON, user-study details, extended qualitative results, and discussions of limitations and future work.}}\\

\noindent The supplementary material is organized as follows:
\resubmit{
\begin{itemize}
    \item \cref{sec:sup_preliminaries} reviews diffusion and latent diffusion models.
    \item \cref{sec:sup_implementation} provides additional implementation details, including the architecture, human priors, and detailed formulation of the Reliability Net.
    \item \cref{sec:dataset_analysis} describes the construction of the multi-view DeepFashion setting.
    \item \cref{sec:additional_ablations} presents additional ablations on the reliability loss weight $\lambda_{\mathrm{rel}}$ and similarity design.
    \item \cref{sec:supp_analysis} provides additional analyses of computational complexity, multi-reference baselines, reliability ranking, reliability heatmaps, missing views, view duplication, and reference-view permutation.
    \item \cref{sec:robustmvton} describes the reproduction details of Robust-MVTON*.
    \item \cref{sec:user_study_details} provides details of the user study.
    \item \cref{sec:additional qualitative results} presents additional qualitative results.
    \item \cref{sec:limitations} discusses limitations and future directions.
    \end{itemize}
}

\section{Preliminaries: Diffusion Models for image synthesis.}
\label{sec:sup_preliminaries} 
Diffusion Models \cite{ho2020denoising,song2020denoising} are a family of generative models that are based on a two-stage stochastic process, including a forward diffusion process and a reverse denoising process. In the forward process, Gaussian noise is gradually added to the data samples over a sequence of time steps until the data distribution converges to an isotropic Gaussian. Given an input image $x$, and a pre-defined variance schedule $\beta_t$, the forward process can be defined as follows:
\begin{equation}
    q(x_t|x_0) = \mathcal{N}(x_t; \sqrt{\bar{\alpha_t}}x_0, (1 - \bar{\alpha_t})I)
\end{equation}
where $t \in \{1,...,T\}$ is the timestep, $\alpha_t := 1 - \beta_t$, and $\bar{\alpha_t} := \prod_{s=1}^{t}\alpha_s$. The reverse process learns to recreate the true sample by iteratively sampling from the parameterized distribution:
\begin{equation}
    p_\theta(x_{t-1}|x_t) = \mathcal{N}(x_{t-1}; \mu_\theta(x_t, t), \Sigma_\theta(x_t, t))
\end{equation}

Latent Diffusion Models (LDM)\cite{rombach2022high} perform the diffusion process in the latent space of a fixed variational autoencoder (VAE) ($\xi$), which is more computationally efficient while maintaining the quality of the synthesis. Built upon this, Stable Diffusion \cite{rombach2022high}, trained on the massive LAION dataset \cite{schuhmann2022laion}, is a foundation text-to-image model possessing a strong semantic prior and is often utilized for downstream tasks, including our ReliMVTON. In terms of loss function, diffusion models generally learn to minimize the L2 distance:
\begin{equation}
    \mathcal{L}_{\text{LDM}} 
= \mathbb{E}_{x_0, \epsilon, t}\left[\left\|\epsilon - \hat{\epsilon}_{\theta}(x_t ; c, t)\right\|_2^2\right]
\end{equation}
where $\epsilon$ is the added Gaussian noise, and $\hat{\epsilon}_{\theta}(x_t; c, t)$ is the noise predicted by the model using the input at timestep $t$ and condition $c$.

\section{Additional Implementation Details}
\label{sec:sup_implementation}
\noindent \textbf{Architecture.} We adopt the autoencoder and the denoising UNet architecture of the Stable Diffusion v1.5 \cite{rombach2022high}. The Garment Net is initialized from Stable Diffusion v1.5 and is kept frozen during the training process. To remove interactions with textual inputs, we bypass the cross-attention layers in the Garment Net, similar to \cite{chong2024catvton}. The Denoising Net is initialized from the weights of the Paint-by-Example \cite{yang2023paint}. \\

\noindent \textbf{Human Priors.} To obtain dense human body correspondence maps, we use the DensePose \cite{guler2018densepose} estimator implemented in the Detectron2 \cite{wu2019detectron2} library. Human pose keypoints are extracted using MediaPipe \cite{lugaresi2019mediapipe}, and human parsing results are obtained using SCHP \cite{li2020self}. \\

\noindent \resubmit{\textbf{Role of Weak Correspondence Regularization.} SuperPoint and LightGlue are used only to generate pseudo-targets during training and are not required at inference. Pairs without reliable matches are excluded from \(L_{\mathrm{rel}}\). These sparse 2D matches serve only as weak spatial supervision and impose no explicit 3D geometric assumptions.} \\

\noindent \textbf{Detailed Formulation of Reliability Net.}
For each reference view, we concatenate the reference image $I_r^i$, garment mask $M_r^i$, and pose representation $P_r^i$. For the target branch, we use the clothing-agnostic target image $x_m$ and the target pose $P_t$. Since the reference and target inputs have different channel dimensions, we first project them into a common input space:
\begin{equation}
X_r^i = \phi_r\left([I_r^i, M_r^i, P_r^i]\right),
\qquad
X_t = \phi_t\left([x_m, P_t]\right),
\end{equation}
where $\phi_r(\cdot)$ and $\phi_t(\cdot)$ denote lightweight convolutional projection layers, and $[\cdot]$ denotes channel-wise concatenation. The projected inputs are then passed through a shared encoder $E(\cdot)$:
\begin{equation}
F_r^i = E(X_r^i),
\qquad
F_t = E(X_t),
\end{equation}
where $F_r^i, F_t \in \mathbb{R}^{C \times \frac{H}{8} \times \frac{W}{8}}$. Sharing the encoder encourages the reference and target branches to lie in a common feature space.

We compute a local cosine-similarity response between the reference and target feature maps:
\begin{equation}
A_r^i(u,v) =
\frac{
\left\langle F_r^i(:,u,v), F_t(:,u,v) \right\rangle
}{
\left|F_r^i(:,u,v)\right|_2
\left|F_t(:,u,v)\right|_2 + \epsilon
},
\end{equation}
where $(u,v)$ denotes a spatial location and $\epsilon$ is a small constant for numerical stability. The response map $A_r^i$ provides a target-conditioned compatibility cue for the reference view. \resubmit{Importantly, this same-location response is used as a lightweight compatibility cue rather than a dense correspondence estimator. The shared pose-conditioned encoder provides a common feature space, while cross-pose geometry is further encouraged by the weak correspondence regularization.} Finally, we concatenate this response with the reference feature map and predict the reliability heatmap:
\begin{equation}
h_r^i =
\sigma \left(
H\left([F_r^i, A_r^i]\right)
\right),
\end{equation}
where $H(\cdot)$ is the heatmap prediction head and $\sigma(\cdot)$ is the sigmoid function. The resulting $h_r^i$ is defined in the spatial coordinates of the $i$-th reference view and serves as a soft spatial prior for multi-view feature aggregation.

\vspace{-3pt}
\section{Multi-View Dataset Construction}
\label{sec:dataset_analysis}
\begin{figure}[t]
    \centering
    \includegraphics[width=1.0\linewidth]{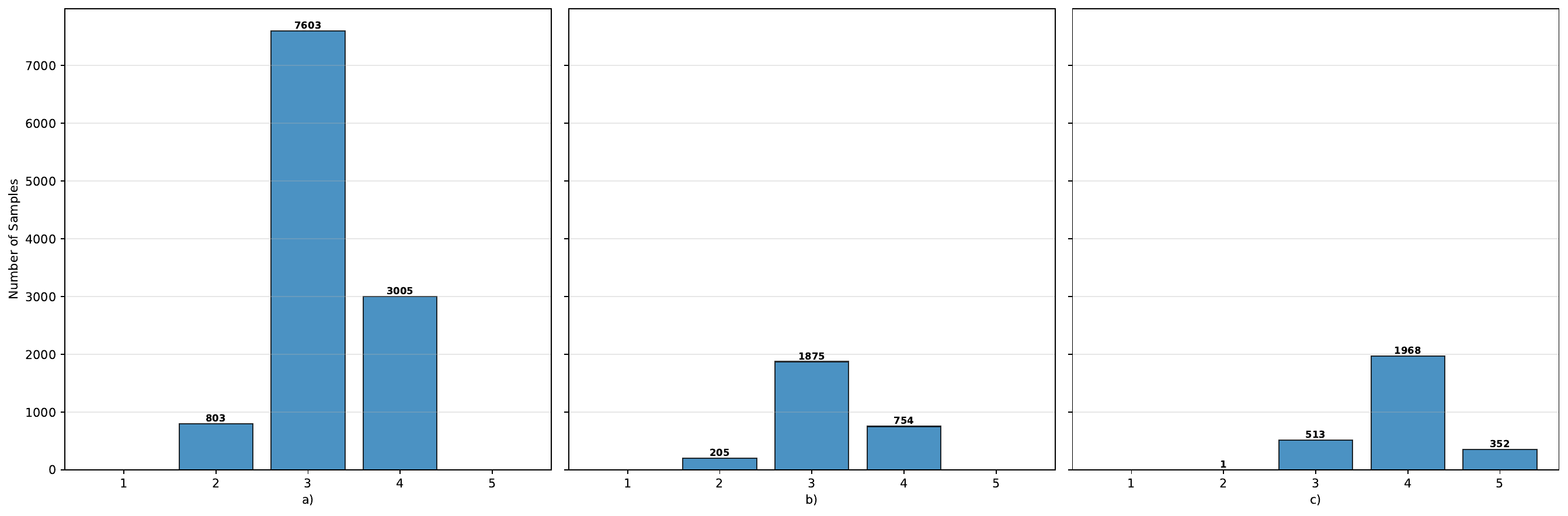}
    \caption{Distribution of the number of available reference views in the DeepFashion \cite{liu2016deepfashion} dataset. a) Training set, b) Test set under the paired setting, c) Test set under the unpaired setting.}
    \label{fig:deepfashion_stats}
\end{figure}

\noindent \resubmit{\textbf{Dataset Split.}
For the multi-view virtual try-on task, we use the DeepFashion \cite{liu2016deepfashion} dataset and construct an 80:20 split by \texttt{garment\_id}, ensuring that all views of the same garment belong exclusively to either training or testing. \cref{fig:deepfashion_stats} shows the distribution of available garment views, with at most five views per garment.} \\

\vspace{-5pt}
\noindent \resubmit{\textbf{Reference-Set Construction.}
In the paired setting, one view is held out as the target, leaving at most four valid reference views. We therefore use up to four references during training; missing inputs are zero-padded, with attention masks applied in the Multi-view Attention layers to prevent attention to padded features. In the unpaired setting, the target person is paired with a different garment identity, allowing all available garment views to be used, with up to five valid references at inference.} \\

\vspace{-5pt}
\noindent \resubmit{\textbf{Split Limitation.} Garment-disjointness is enforced by construction, ensuring that the same garment does not appear in both training and testing. DeepFashion does not provide reliable person-identity annotations, so person-disjointness cannot be verified. All compared methods are evaluated on the same test split, ensuring a consistent comparison.}

\vspace{-5pt}
\section{Additional Ablation Studies}
\label{sec:additional_ablations}
\subsection{Effects of the reliability loss weight $\lambda_{rel}$.}
\begin{table}[h]
\resizebox{\linewidth}{!}{%
\begin{tabular}{c|ccccc}
\hline
\multirow{2}{*}{$\lambda_{rel}$} & \multicolumn{5}{c}{DeepFashion}                                                        \\
                                 & FID (pair/unp.) ↓                      & KID (pair/unp.) ↓             & SSIM↑               & LPIPS ↓             & DISTS ↓ \\ \hline
0.01                             & 6.27/9.17                              & \underline{0.80}/1.79         & 0.727               & \underline{0.239}   & \underline{0.181}   \\
0.05                             & 6.25/\underline{9.06}                  & \underline{0.80}/1.71         & \textbf{0.725}      & \underline{0.239}   & \underline{0.181}   \\
\textbf{0.1}                     & \textbf{6.22}/\textbf{9.05}            & \textbf{0.79}/\textbf{1.61}   & \textbf{0.725}      & \textbf{0.238}      & \underline{0.181}   \\
0.2                              & \underline{6.23}/9.11                  & 0.82/\underline{1.65}         & \underline{0.726}   & \textbf{0.238}      & \textbf{0.180}   \\
0.5                              & 6.28/9.14                              & 0.82/\underline{1.65}         & \underline{0.726}   & \underline{0.239}   & \textbf{0.180}   \\ \hline
\end{tabular}
}
\caption{Effects of the hyperparameter $\lambda_{rel}$.  All models are trained for 10K steps under identical settings to isolate the effect of $\lambda_{rel}$
. The best performance for each metric is indicated in \textbf{bold}, and the second-best is \underline{underlined}.}
\label{tab:ablation_lambda_rel}
\vspace{-10pt}
\end{table}
We conduct an ablation study to analyze the impact of the reliability loss weight $\lambda_{rel}$. Specifically, we perform a grid search over the values $\{0.01$, $0.05$, $0.1$, $0.2$, $0.5\}$. For each configuration, the model is trained for 10K steps under the same training settings to ensure a fair comparison. Quantitative results are reported in \cref{tab:ablation_lambda_rel}. Overall, the performance is relatively stable across different values, indicating that ReliMVTON is not overly sensitive to this hyperparameter. Among them, $\lambda_{rel}=0.1$ achieves the best FID and paired KID, while maintaining competitive SSIM, LPIPS, and DISTS scores. 
Using a larger weight slightly improves some perceptual metrics, but does not consistently improve the overall performance. 
Therefore, we set $\lambda_{rel}=0.1$ as the default in all experiments.

\subsection{\resubmit{Alternative Similarity Design}}
\begin{table}[h]
\vspace{-5pt}
\resizebox{\linewidth}{!}{%
\begin{tabular}{c|cccccc}
\toprule
\resubmit{Method}
& \resubmit{FID (pair/unp.) ↓}
& \resubmit{KID (pair/unp.) ↓}
& \resubmit{SSIM↑}
& \resubmit{LPIPS ↓}
& \resubmit{DISTS ↓}
& \resubmit{GFLOPS} \\ 
\midrule

\resubmit{Global Correlation Matrix}
& \resubmit{4.79/7.90}
& \resubmit{0.14/0.64}
& \resubmit{0.731}
& \resubmit{0.230}
& \resubmit{0.172}
& \resubmit{58.97} \\

\resubmit{Cosine Similarity}
& \resubmit{4.76/7.70}
& \resubmit{0.18/0.54}
& \resubmit{0.737}
& \resubmit{0.227}
& \resubmit{0.172}
& \resubmit{54.13} \\
\bottomrule
\end{tabular}
}
\caption{\resubmit{Same-location cosine vs. global correlation on the Deep Fashion \cite{liu2016deepfashion} dataset for the two-view try-on task}}
\label{tab:ablation_global_correspondence}
\vspace{-5pt}
\end{table}
\resubmit{To examine whether same-location cosine similarity limits cross-pose matching, we replace it with maximum-over-position global correlation between reference and target features. As shown in \cref{tab:ablation_global_correspondence}, global correlation improves only the paired KID, while cosine similarity performs better or comparably on the remaining metrics with lower computational cost. This suggests that the lightweight same-location response is sufficient as a compatibility cue and avoids the additional cost of global correlation.}

\section{Additional Analyses}
\label{sec:supp_analysis}

\subsection{Complexity Analysis}
\label{sec:complexity}
\begin{figure}[h]
    \centering
    \includegraphics[width=1.0\linewidth]{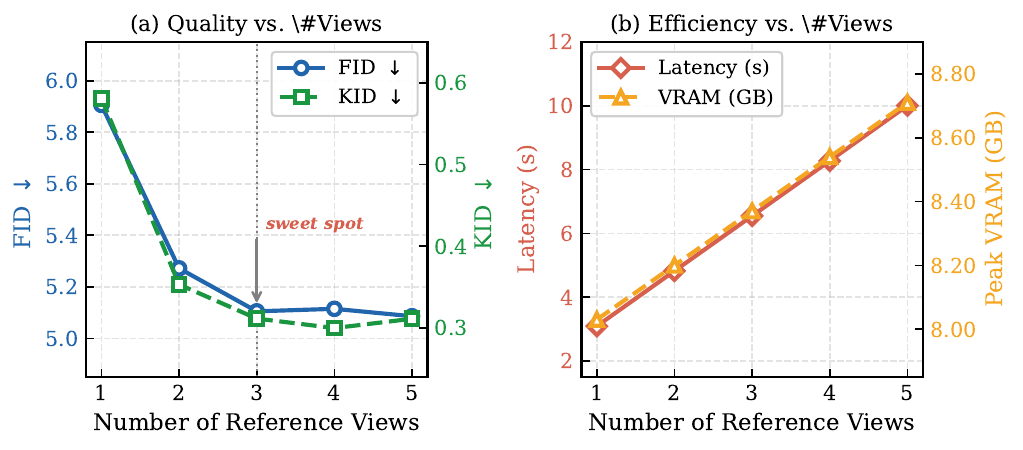}
    \caption{\resubmit{Quality and efficiency of ReliMVTON as the number of reference views increases.}}
    \label{fig:multiview_scalability}
\end{figure}

\begin{table}[h]
\resizebox{\linewidth}{!}{%
\begin{tabular}{c|ccc}
\hline
\# Views & Latency (s) & GFLOPs & Peak VRAM (GB) \\ \hline
1                 & 3.094 ± 0.004    & 1270.58         & 8.03               \\
2                 & 4.824 ± 0.000    & 1947.43         & 8.20               \\
3                 & 6.551 ± 0.001     & 2624.28         & 8.37               \\
4                 & 8.276 ± 0.001    & 3301.14         & 8.54               \\
5                 & 10.009 ± 0.001   & 3977.99         & 8.71               \\ \hline
\end{tabular}
}
\caption{Efficiency analysis with different numbers of reference views.}
\label{tab:multiview_scalability}
\end{table}

A practical advantage of our Multi-view Attention (MVA) design is its linear scalability with respect to the number of reference views $n$. In each attention layer, the query tensor $Q=Q_z$ is derived only from the denoising latent $z_t$ and has a fixed sequence length $T$, independent of $n$. The key and value tensors are formed by concatenating the denoising features with reference features from all views:
\begin{equation}
K = [K_z, \tilde{K}_r^1, \ldots, \tilde{K}_r^n],
\qquad
V = [V_z, V_r^1, \ldots, V_r^n].
\end{equation}
Therefore, the attention computation has complexity
\begin{equation}
O\big(T(T+nT_r)d\big)
=
O(T^2d) + O(nTT_rd),
\end{equation}
where $T_r$ is the sequence length of each reference view and $d$ is the feature dimension. Since $T$ and $T_r$ are fixed for a given resolution, the additional cost grows linearly with $n$. This is more efficient than full bidirectional self-attention over all target and reference tokens, which would scale as $O((T+nT_r)^2d)$.

To empirically verify this behavior, we measure inference speed, GFLOPs, and peak GPU memory usage while increasing the number of reference views from 1 to 5, and report the results in \cref{tab:multiview_scalability}. The computational cost and memory usage increase gradually with the number of references, confirming that ReliMVTON can support variable-size multi-view inputs without incurring quadratic overhead.

\subsection{\resubmit{Additional Multi-Reference Baseline}}

\begin{table}[h]
\resizebox{\linewidth}{!}{%
\begin{tabular}{c|c|ccccc}
\toprule
\multicolumn{1}{c|}{\resubmit{Method}} 
& \resubmit{\# Views} 
& \resubmit{FID (pair/unp.) ↓} 
& \resubmit{KID (pair/unp.) ↓} 
& \resubmit{SSIM↑} 
& \resubmit{LPIPS ↓} 
& \resubmit{DISTS ↓} \\
\midrule

\multirow{5}{*}{\begin{tabular}{c}
\resubmit{Qwen Image Edit - 2509 \cite{wu2025qwenimagetechnicalreport}}
\end{tabular}}
& \resubmit{1} 
& \resubmit{12.87/19.21} 
& \resubmit{4.46/8.66} 
& \resubmit{0.692} 
& \resubmit{0.270} 
& \resubmit{0.205} \\

& \resubmit{2} 
& \resubmit{12.12/18.29} 
& \resubmit{4.13/7.86} 
& \resubmit{0.694} 
& \resubmit{0.268} 
& \resubmit{0.201} \\

& \resubmit{3} 
& \resubmit{10.91/16.05} 
& \resubmit{3.55/6.32} 
& \resubmit{0.698} 
& \resubmit{0.262} 
& \resubmit{0.195} \\ 
\cline{3-7}

& \resubmit{4} 
& \multicolumn{5}{c}{\multirow{2}{*}{\resubmit{Not reported}}} \\

& \resubmit{5} 
& \multicolumn{5}{c}{} \\
\midrule

\multirow{5}{*}{\resubmit{ReliMVTON}}
& \resubmit{1} 
& \resubmit{5.91/8.54} 
& \resubmit{0.58/1.21} 
& \resubmit{0.730} 
& \resubmit{0.235} 
& \resubmit{0.179} \\

& \resubmit{2} 
& \resubmit{5.27/8.09} 
& \resubmit{0.35/0.84} 
& \resubmit{0.734} 
& \resubmit{0.230} 
& \resubmit{0.175} \\

& \resubmit{3} 
& \resubmit{5.10/7.88} 
& \resubmit{0.31/0.68} 
& \resubmit{0.736} 
& \resubmit{0.229} 
& \resubmit{0.174} \\

& \resubmit{4} 
& \resubmit{5.11/7.95} 
& \resubmit{0.30/0.74} 
& \resubmit{0.736} 
& \resubmit{0.229} 
& \resubmit{0.173} \\

& \resubmit{5} 
& \resubmit{5.08/7.84} 
& \resubmit{0.31/0.60} 
& \resubmit{0.736} 
& \resubmit{0.228} 
& \resubmit{0.173} \\
\bottomrule
\end{tabular}
}
\caption{\resubmit{Quantitative comparison with the general-purpose multi-reference image editing model Qwen-Image-Edit-2509 \cite{wu2025qwenimagetechnicalreport} on DeepFashion \cite{liu2016deepfashion} dataset for the multi-view try-on task.}}
\label{tab:qwen-image}
\end{table}
\resubmit{
We evaluate Qwen-Image-Edit-2509 \cite{wu2025qwenimagetechnicalreport} (20B) as a general-purpose multi-image editing baseline. The target person and garment reference images are provided as multi-image inputs following the same paired and unpaired reference construction as ReliMVTON. We use a fixed prompt for all samples and follow the recommended inference configuration of the official implementation. Although Qwen-Image-Edit-2509 supports more than three input images, its official documentation reports that optimal multi-image editing performance is achieved with one to three inputs. Consistent with this observation, we found that using four or five garment references led to substantial degradation in try-on quality; therefore, we report quantitative results for up to three references. The exact instruction prompt used for evaluation is reproduced below:
}
\resubmit{
\begin{itemize}
    \item ``The first image shows a person whose clothing has been erased and replaced by a plain grey area. The remaining images show a DIFFERENT person wearing the \textcolor{red}{\{garment\}}, use them only as a reference for that \textcolor{red}{\{garment\}}'s colour, pattern, texture and shape. Redraw the grey area so the first person is wearing that exact \textcolor{red}{\{garment\}}, fitted naturally to their own pose. Do not copy anything else from the reference images: not the reference person's face, hair, skin, body shape, pose or background. Keep the first person's face, hair, skin, body shape, hands, the rest of their clothing, and the background completely unchanged.''
\end{itemize}
}

\resubmit{
The prompt treats the first image as the clothing-agnostic target person and the remaining images solely as garment references. It instructs the model to reconstruct the erased region according to the referenced garment's color, pattern, texture, and shape while adapting it to the target pose. It further discourages transferring person-specific or background information from the reference images and explicitly preserves the target person's appearance, body attributes, remaining clothing, and background. The garment category is specified through the \textcolor{red}{\{garment\}} placeholder.
}

\resubmit{As shown in \cref{tab:qwen-image}, Qwen-Image-Edit-2509 benefits from additional garment references but remains consistently inferior to ReliMVTON across all evaluated metrics. These results suggest that generic multi-image editing can exploit multiple references to some extent, but is less effective than task-specific multi-view garment conditioning for virtual try-on.}

\subsection{\resubmit{Direct Validation of View Reliability}}
\begin{table*}[t]
\resizebox{\linewidth}{!}{%
\begin{tabular}{l|ccccc|ccccc}
\toprule
\multirow{2}{*}{\resubmit{View drop}}
& \multicolumn{5}{c|}{\resubmit{W/o Corr. Reg}}
& \multicolumn{5}{c}{\resubmit{ReliMVTON}} \\
\cline{2-11}

& \resubmit{FID (pair/unp.) ↓}
& \resubmit{KID (pair/unp.) ↓}
& \resubmit{SSIM↑}
& \resubmit{LPIPS ↓}
& \resubmit{DISTS ↓}
& \resubmit{FID (pair/unp.) ↓}
& \resubmit{KID (pair/unp.) ↓}
& \resubmit{SSIM↑}
& \resubmit{LPIPS ↓}
& \resubmit{DISTS ↓} \\
\midrule

\resubmit{None}
& \resubmit{5.16/8.02}
& \resubmit{0.34/0.72}
& \resubmit{0.734}
& \resubmit{0.231}
& \resubmit{0.174}
& \resubmit{5.08/7.84}
& \resubmit{0.31/0.60}
& \resubmit{0.736}
& \resubmit{0.228}
& \resubmit{0.173} \\

\resubmit{Top}
& \resubmit{5.35/8.05}
& \resubmit{0.39/0.89}
& \resubmit{0.731}
& \resubmit{0.233}
& \resubmit{0.175}
& \resubmit{5.31/8.06}
& \resubmit{0.40/0.85}
& \resubmit{0.733}
& \resubmit{0.233}
& \resubmit{0.175} \\

\resubmit{Random}
& \resubmit{5.31/8.05}
& \resubmit{0.39/0.87}
& \resubmit{0.732}
& \resubmit{0.232}
& \resubmit{0.175}
& \resubmit{5.28/8.05}
& \resubmit{0.38/0.82}
& \resubmit{0.734}
& \resubmit{0.232}
& \resubmit{0.175} \\

\resubmit{Bottom}
& \resubmit{5.27/8.05}
& \resubmit{0.38/0.85}
& \resubmit{0.731}
& \resubmit{0.232}
& \resubmit{0.175}
& \resubmit{5.15/8.02}
& \resubmit{0.37/0.78}
& \resubmit{0.734}
& \resubmit{0.232}
& \resubmit{0.175} \\
\bottomrule
\end{tabular}
}
\caption{\resubmit{Leave-one-view-out analysis on DeepFashion for the multi-view try-on setting, with and without correspondence regularization. Views are removed according to their predicted reliability ranking: Top, Random, or Bottom.}}
\label{tab:leave_one_view}
\end{table*}

\resubmit{To directly assess whether the predicted reliability scores reflect view importance, we conduct a leave-one-view-out analysis. Views are ranked by predicted reliability, and the highest-ranked (Top), lowest-ranked (Bottom), or a randomly selected view is removed at inference. As shown in \cref{tab:leave_one_view}, removing the Top view causes the largest degradation, increasing FID from 5.08/7.84 to 5.31/8.06. A similar trend is observed without correspondence regularization, suggesting that meaningful view preferences can emerge from the denoising objective alone, while correspondence supervision serves as an auxiliary regularizer.}

\subsection{Reliability Heatmap Analysis}
\label{sec:heatmap_analysis}
\begin{figure}
    \centering
    \includegraphics[width=1.0\linewidth]{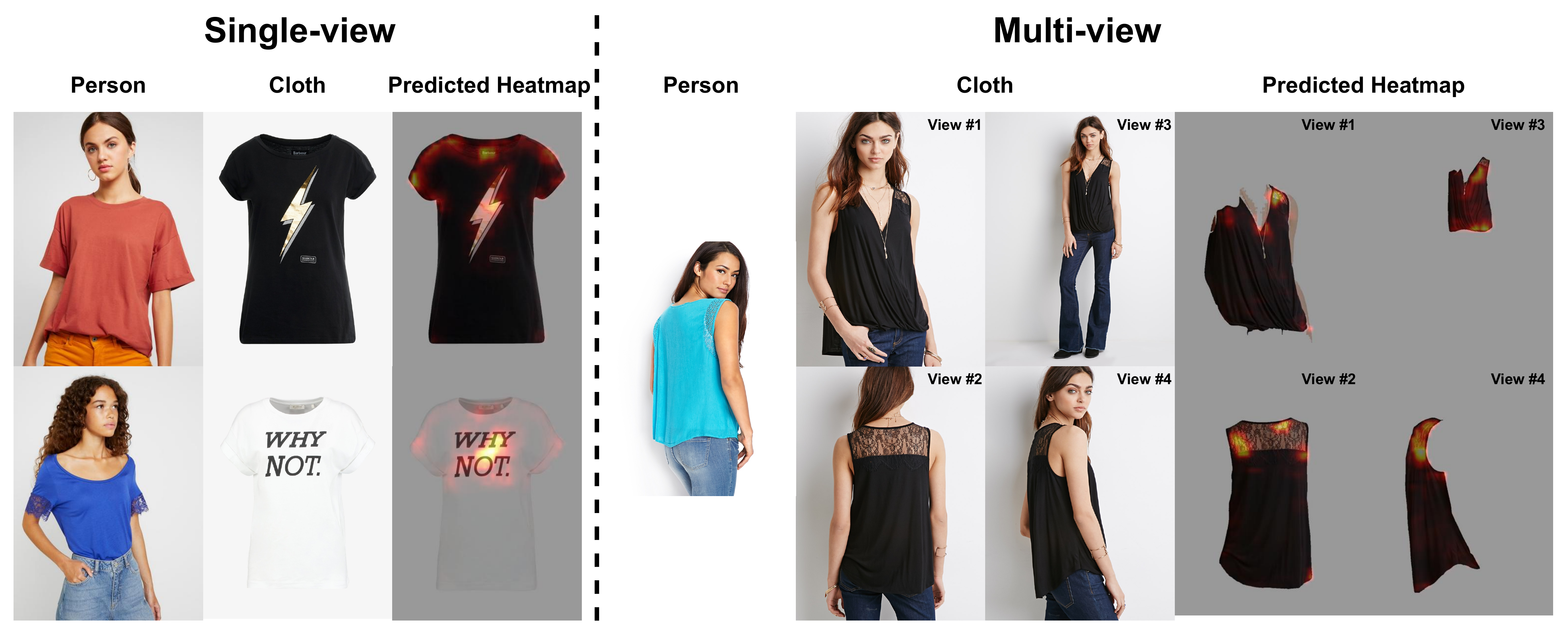}
    \caption{The reliability heatmaps predicted by the Reliability Net in single-view and multi-view settings}
    \label{fig:heatmap ablation}
\end{figure}
To better understand the behavior of the proposed Reliability Net, we visualize the predicted reliability heatmaps in \cref{fig:heatmap ablation}. In the single-view setting, the predicted heatmaps tend to focus on distinctive garment regions such as logos and textual patterns. In the multi-view setting, the reliability maps exhibit clear view-dependent patterns. Different reference views receive attention on complementary garment regions depending on their visibility and geometric consistency with the target pose. 

For instance, views that better match the target viewpoint are assigned higher importance, while less informative regions from other views are suppressed. These results suggest that the ReliabilityNet effectively learns to identify informative regions across views, enabling more reliable feature aggregation in the try-on process.

\subsection{Missing View Analysis}
\label{sec:missing_view}

\begin{figure}
    \centering
    \includegraphics[width=1.0\linewidth]{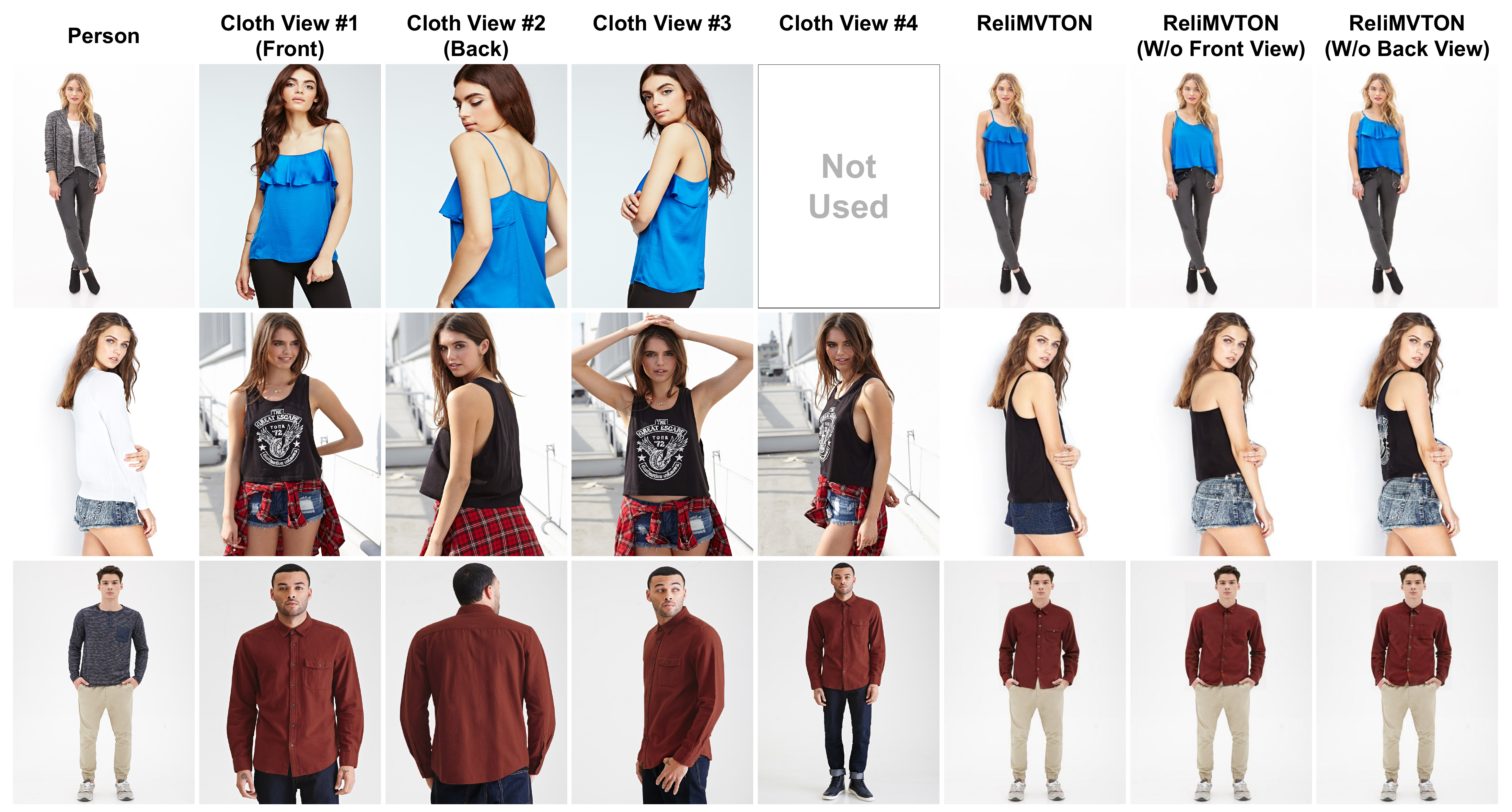}
    \caption{Qualitative results of ReliMVTON under missing-view conditions.}
    \label{fig:Missing View Analysis}
\end{figure}

\begin{table}[]
\resizebox{\linewidth}{!}{%
\begin{tabular}{c|ccccc}
\hline
\multirow{2}{*}{\# Views}                                         & \multicolumn{5}{c}{DeepFashion}                                   \\
                                                                  & FID (pair/unp.) ↓ & KID (pair/unp.) ↓ & SSIM↑ & LPIPS ↓ & DISTS ↓ \\ \hline
All views                                                         & 5.08/7.84         & 0.31/0.60         & 0.736 & 0.228   & 0.173   \\
W/o Front View                                                    & 5.54/8.13         & 0.49/0.87         & 0.732 & 0.232   & 0.175   \\
W/o Back View                                                     & 5.55/8.31         & 0.49/1.03         & 0.730 & 0.233   & 0.175   \\ \hline
\end{tabular}
}
\caption{Missing-view robustness on DeepFashion. We remove either the frontal or back view during inference and evaluate ReliMVTON using the remaining references.}
\label{tab:missing_view}
\end{table}
To evaluate the robustness of ReliMVTON under incomplete reference sets, we conduct a missing-view experiment during inference. Starting from the full multi-view reference set, we remove either the frontal view or the back view and generate try-on results using only the remaining references. We focus on these two canonical views because they typically contain the most distinctive and complementary garment information, while intermediate side views are often partially redundant with them. Therefore, removing the front or back view provides a more challenging and meaningful test of robustness under missing-view conditions. The results are reported in \cref{tab:missing_view} and \cref{fig:Missing View Analysis}. When the missing view contains unique details not covered by the remaining views, reconstruction quality is noticeably affected, as seen in the ruffled neckline in the first row and open-back design in the second row of \cref{fig:Missing View Analysis}. Conversely, when the remaining views provide sufficient coverage, our method produces consistent results regardless of which view is absent, as shown in the third row.

\subsection{\resubmit{Duplicated View Analysis}} 
\begin{table}[h]
\resizebox{\linewidth}{!}{%
\begin{tabular}{l|ccccc}
\toprule
\multicolumn{1}{c|}{\resubmit{Duplication}}
& \resubmit{FID (pair/unp.) ↓}
& \resubmit{KID (pair/unp.) ↓}
& \resubmit{SSIM↑}
& \resubmit{LPIPS ↓}
& \resubmit{DISTS ↓} \\ 
\midrule

\resubmit{None}
& \resubmit{5.08/7.84}
& \resubmit{0.31/0.60}
& \resubmit{0.736}
& \resubmit{0.228}
& \resubmit{0.173} \\

\resubmit{View \#1 $\times$ 1}
& \resubmit{5.11/7.90}
& \resubmit{0.40/0.67}
& \resubmit{0.734}
& \resubmit{0.230}
& \resubmit{0.174} \\

\resubmit{View \#1 $\times$ 2}
& \resubmit{5.12/7.93}
& \resubmit{0.39/0.69}
& \resubmit{0.733}
& \resubmit{0.231}
& \resubmit{0.174} \\

\resubmit{View \#1 $\times$ 3}
& \resubmit{5.19/7.95}
& \resubmit{0.44/0.71}
& \resubmit{0.733}
& \resubmit{0.231}
& \resubmit{0.174} \\ 
\bottomrule
\end{tabular}
}
\caption{\resubmit{Effect of duplicated reference views on Deep Fashion \cite{liu2016deepfashion} under the multi-view try-on setting. View \#1 is progressively duplicated while the remaining reference set is kept unchanged.}}
\label{tab:ablation_duplicated_view}
\end{table}

\resubmit{To examine the effect of redundant references, we progressively duplicate the same garment view while keeping the remaining reference set unchanged. As shown in \cref{tab:ablation_duplicated_view}, increasing duplication generally degrades performance, with paired FID rising from 5.08 to 5.19 when three duplicates are added. Similar degradation is observed in SSIM and LPIPS. This suggests that additional views are most beneficial when they provide complementary garment information rather than redundant observations.
}

\subsection{\resubmit{Reference-View Permutation Analysis}}
\begin{table}[h]
\resizebox{\linewidth}{!}{%
\begin{tabular}{c|ccccccc}
\toprule
\begin{tabular}[c]{@{}c@{}}
\resubmit{Permutation}\\
\resubmit{Seed}
\end{tabular}
& \resubmit{FID (pair/unp.) ↓}
& \resubmit{KID (pair/unp.) ↓}
& \resubmit{SSIM↑}
& \resubmit{LPIPS ↓}
& \resubmit{DISTS ↓}
& \begin{tabular}[c]{@{}c@{}}
\resubmit{No. Identical}\\
\resubmit{Images}
\end{tabular}
& \multicolumn{1}{l}{\resubmit{\%Pixel \textgreater 2/255}} \\
\midrule

\resubmit{40}
& \resubmit{5.08/7.83}
& \resubmit{0.30/0.60}
& \resubmit{0.736}
& \resubmit{0.228}
& \resubmit{0.173}
& \multirow{3}{*}{\resubmit{455/2834}}
& \multirow{3}{*}{\resubmit{9.058\%}} \\

\resubmit{42}
& \resubmit{5.08/7.84}
& \resubmit{0.31/0.60}
& \resubmit{0.736}
& \resubmit{0.228}
& \resubmit{0.173}
&
& \\

\resubmit{44}
& \resubmit{5.07/7.84}
& \resubmit{0.30/0.60}
& \resubmit{0.737}
& \resubmit{0.228}
& \resubmit{0.173}
&
& \\
\bottomrule
\end{tabular}
}
\caption{\resubmit{Effect of reference-view permutation on DeepFashion under the multi-view try-on setting. The same reference set is randomly shuffled using three different seeds.}}
\label{tab:ablation_view_permutation}
\end{table}
\resubmit{To examine sensitivity to reference ordering, we randomly permute the same garment-view set using three different seeds. As shown in \cref{tab:ablation_view_permutation}, performance remains highly stable across permutations, with all evaluation metrics varying by at most 0.01. On average, 455 out of 2,834 generated images are identical across pairwise permutation comparisons, while 9.058\% of pixels differ by more than 2/255. These results indicate that ReliMVTON is empirically insensitive to reference-view ordering, although it does not explicitly enforce exact permutation invariance.}

\section{Reproduction Details of Robust-MVTON*}
\label{sec:robustmvton}
Since the official implementation of Robust-MVTON~\cite{zhang2025robust} is not publicly available, we reproduce it based on the two main components described in the original paper: Cross-Pose Feature Alignment and Fusion and the Coarse-to-Fine Latent Diffusion Model \cite{lu2024coarse}. We refer to this reproduced version as RobustMVTON*. Following the paper, we instantiate the pose, spatial-label, and clothing branches as independent Swin-Base Transformers \cite{liu2021swin}, initialized from ImageNet-pretrained checkpoints~\cite{deng2009imagenet} at $384$ resolution. Each branch extracts a four-scale feature pyramid for the front-view, back-view, and target-view inputs.

Cross-pose alignment is implemented using two linear projectors, $\mathrm{Linear}_f$ and $\mathrm{Linear}_b$, shared across the pose, spatial-label, and clothing modalities. The aligned front- and back-view features are fused by addition following Eqs.~(1), (3), and (4) of Robust-MVTON. The fused clothing features are injected into the up-blocks of the denoising UNet through an appearance encoder. The target-view pose and clothing-agnostic spatial-label features are concatenated along the channel dimension and mapped to each down-block through $1\times1$ convolutions as additive residuals. For fair comparison, Robust-MVTON* and ReliMVTON use the same preprocessing pipeline, including the generation of clothing-agnostic inputs and human priors. The model is trained end-to-end with the combined objective:

\begin{equation}
\mathcal{L}{\mathrm{diff}}
+
\lambda \mathcal{L}{\mathrm{pose}}
+
\mu \mathcal{L}{\mathrm{label}},
\end{equation}
where $\mathcal{L}{\mathrm{pose}}$ and $\mathcal{L}_{\mathrm{label}}$ are $\ell_1$ losses between the fused and target features, aggregated over all four encoder scales. We set $\lambda=\mu=0.01$, following the original paper. 

We optimize the model using Adam with a learning rate of $1\times10^{-4}$, a $1000$-step linear warm-up, and multi-step learning-rate decay with a decay factor of $0.1$. Training is performed in bfloat16 mixed precision with a global batch size of $96$ for up to $200$ epochs. We use a DDIM~\cite{song2020denoising} noise scheduler with cubic timestep sampling during training and $50$ denoising steps with a Classifier-Free guidance scale of $2.0$ at inference. Ground-truth images are processed at $512\times512$, while conditioning inputs, including clothing, pose, and spatial-label maps, are resized to $256\times256$.

\section{\resubmit{User Study Details}}
\label{sec:user_study_details}
\resubmit{
Following StableVITON \cite{kim2024stableviton}, we conducted a pairwise user study in which participants compared two try-on images, one generated by ReliMVTON and the other by a baseline method. Each pair was evaluated according to three criteria: (1) visual fidelity, (2) preservation of person attributes, and (3) clothing identity. We adopted the same evaluation questions as StableVITON for these criteria. The questions were formulated as follows:
}
\begin{itemize}
    \item \resubmit{Fidelity: Choose which image better exhibits resemblance to reality in aspects such as the human body and color harmony.}
    \item \resubmit{Person Attributes: Choose which image better maintains features like skin tone, pose, and appearance from the input image.}
    \item \resubmit{Clothing Identity: Choose which image better preserves characteristics such as the design, logo, and shape of the input clothing.}
\end{itemize}

\resubmit{Comparison pairs were randomly sampled from the generated outputs of the compared models. The study involved 40 participants in total. Method identities were hidden, and the left-right order of the two outputs was randomized for each trial to reduce positional bias.}

\section{Additional Qualitative Results}
\label{sec:additional qualitative results}
\begin{figure*}
    \centering
    \includegraphics[width=1.0\linewidth]{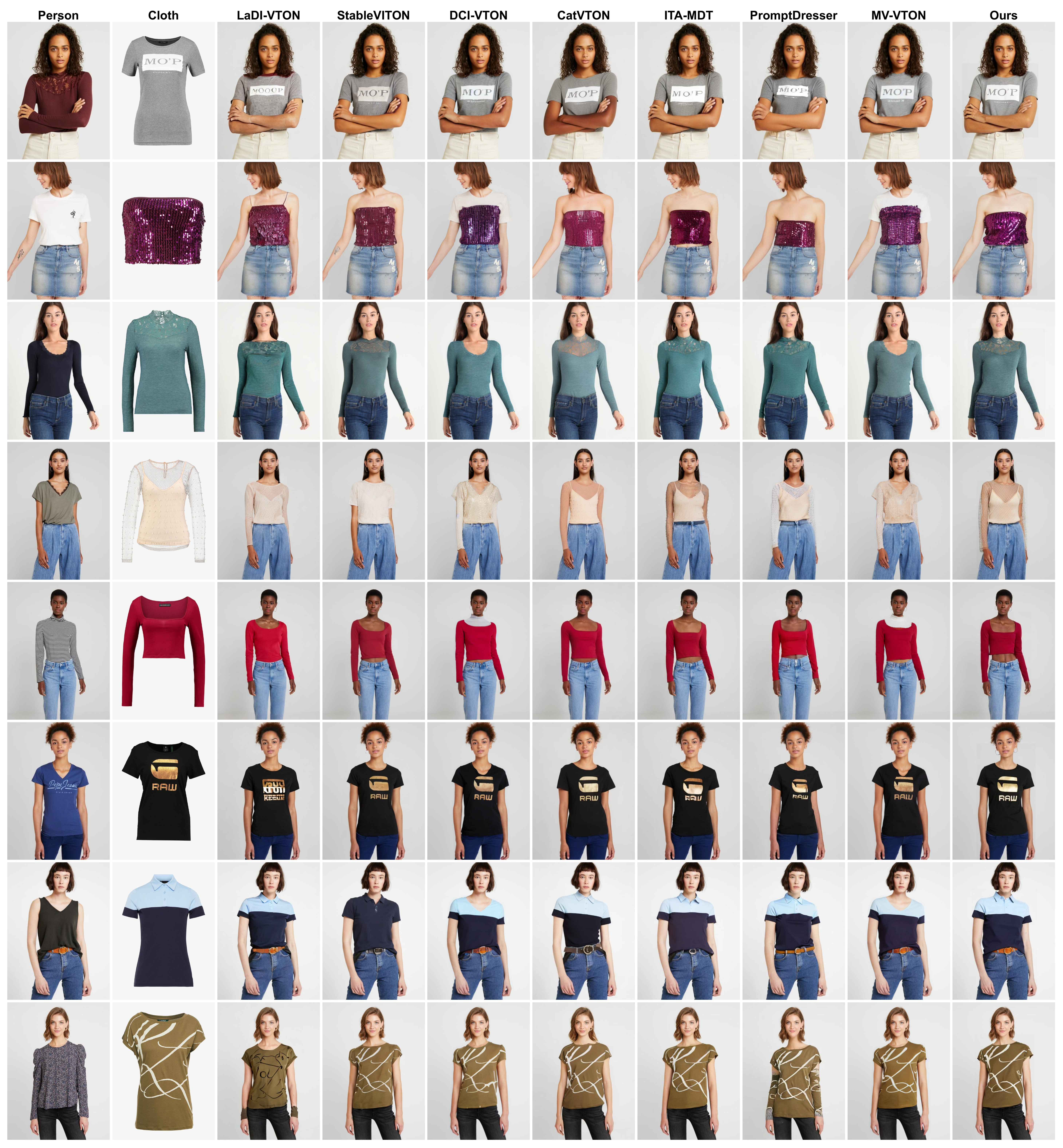}
    \caption{Additional qualitative results for the single-view try-on task on the VITON-HD \cite{choi2021viton} dataset.}
    \label{fig:supp_vitonhd}
\end{figure*}

\begin{figure*}
    \centering
    \includegraphics[width=0.7\linewidth]{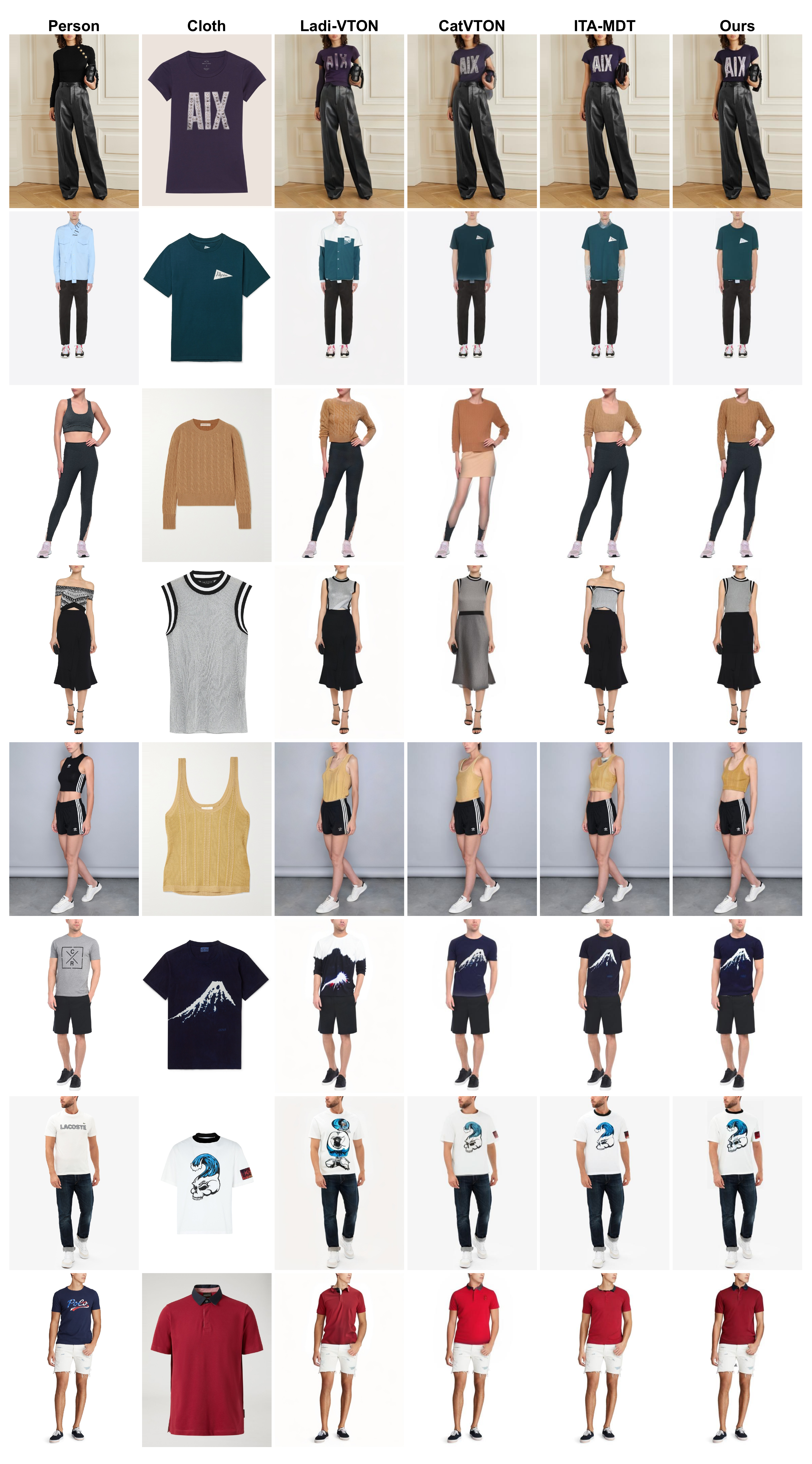}
    \caption{Additional qualitative results for the single-view try-on task on the DressCode-Upper \cite{morelli2022dress} dataset}
    \label{fig:supp_dresscode}
\end{figure*}

\begin{figure*}
    \centering
    \includegraphics[width=1.0\linewidth]{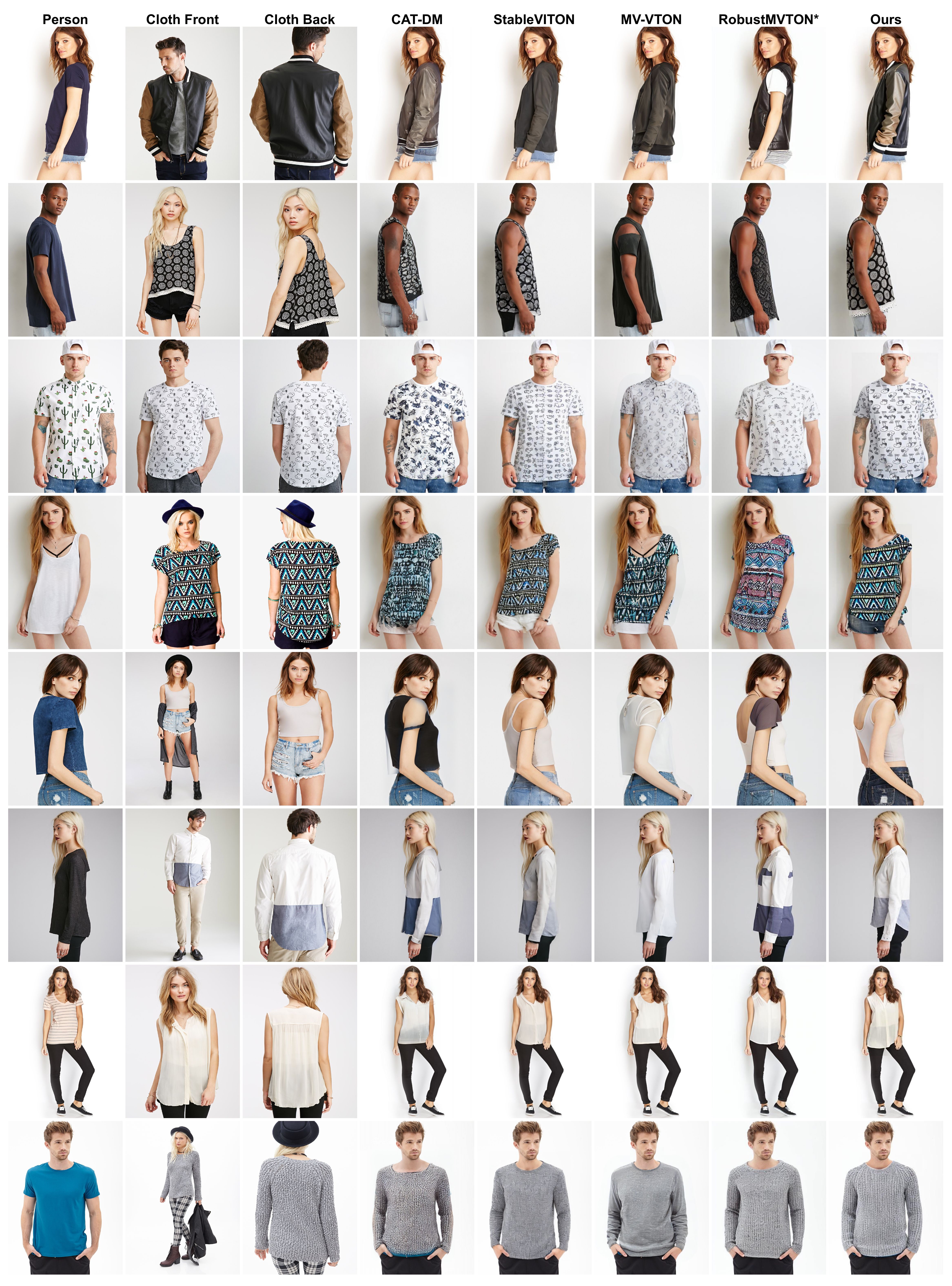}
    \caption{Additional qualitative results for the two-view try-on task on the DeepFashion \cite{liu2016deepfashion} dataset.}
    \label{fig:supp_deepfashion_two}
\end{figure*}

\begin{figure*}
    \centering
    \includegraphics[width=1.0\linewidth]{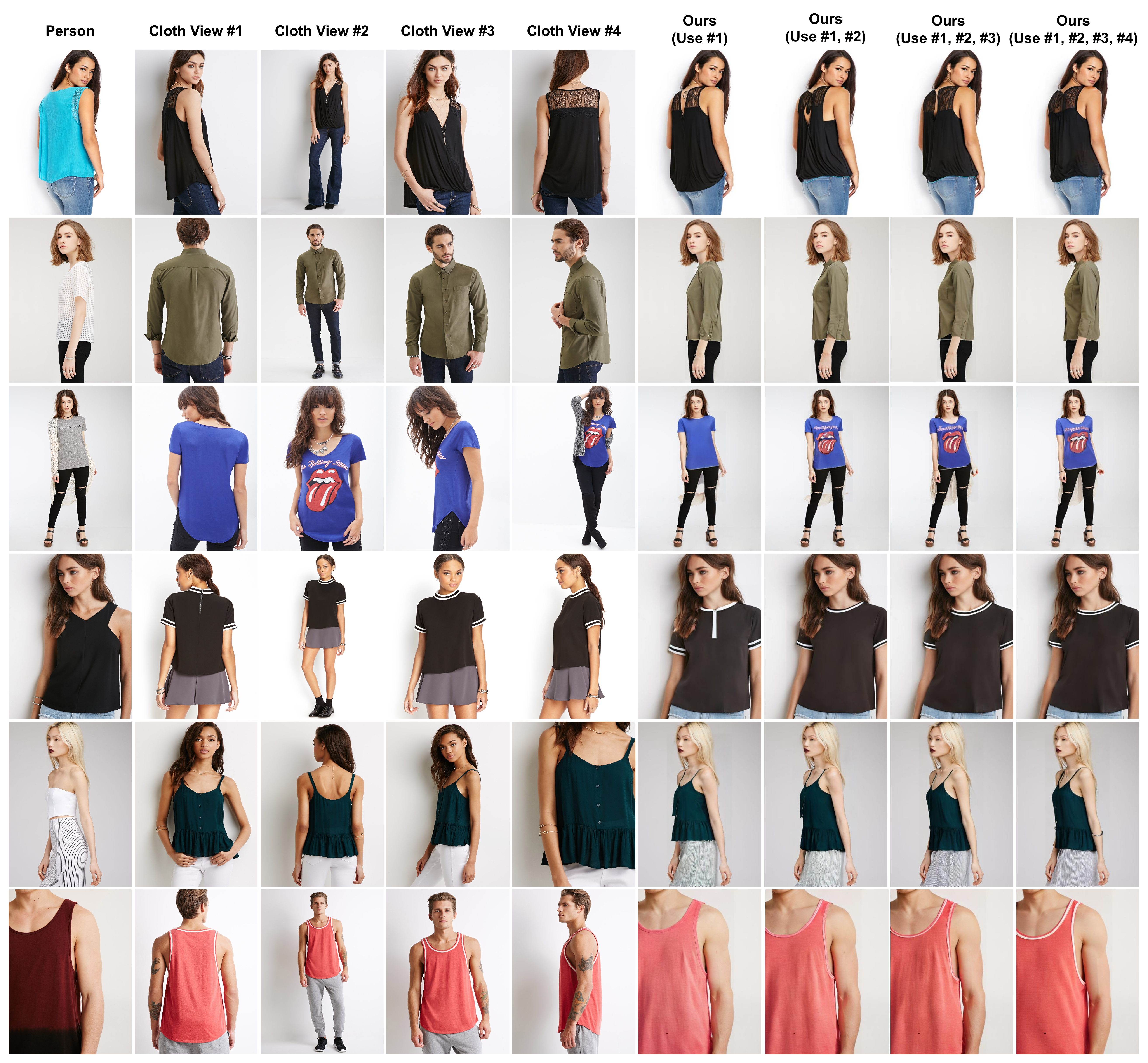}
    \caption{Additional qualitative results for the multi-view try-on task on the DeepFashion \cite{liu2016deepfashion} dataset.}
    \label{fig:supp_deepfashion_multi}
\end{figure*}

\begin{figure*}
    \centering
    \includegraphics[width=1.0\linewidth]{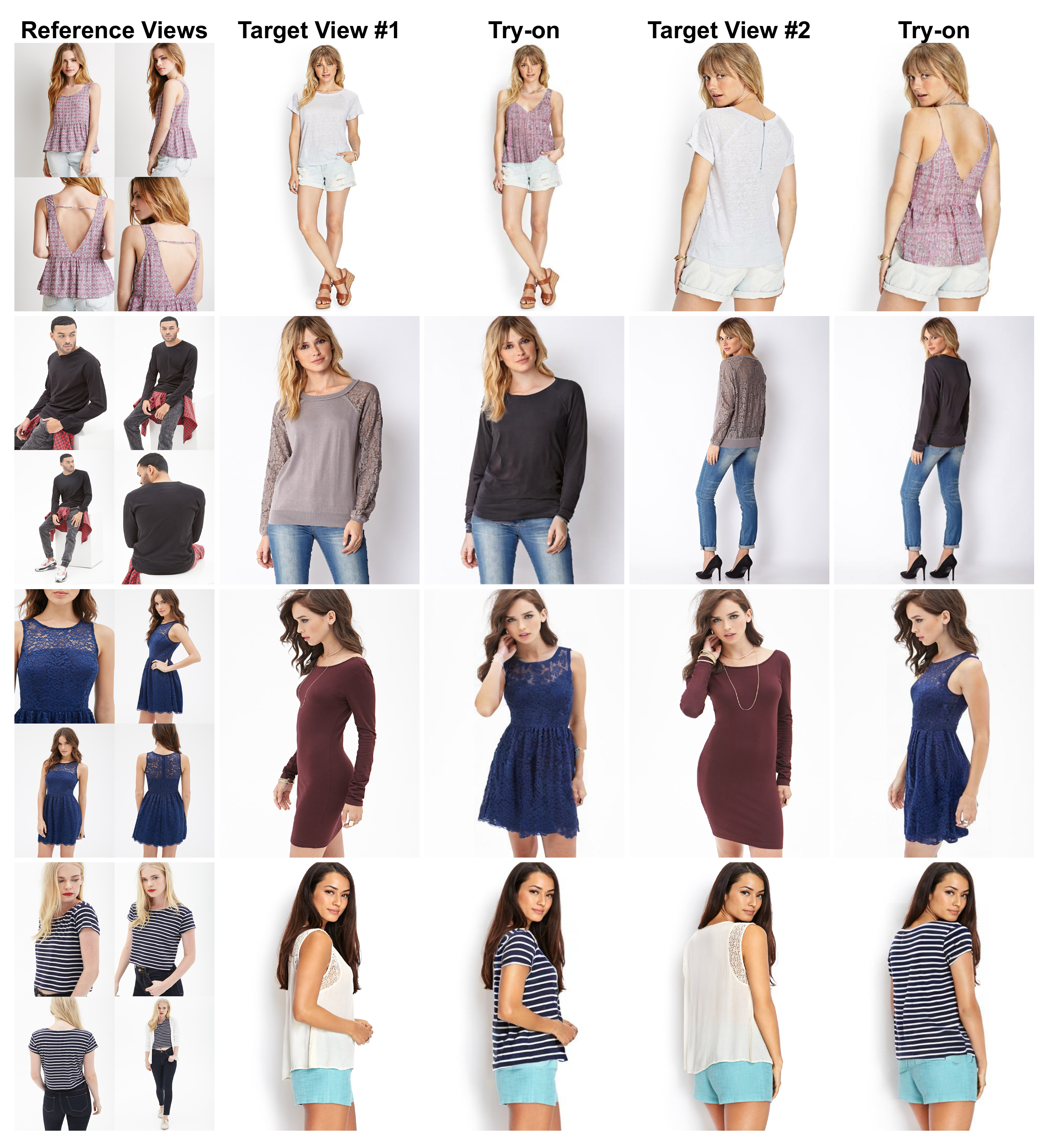}
    \caption{Multiple target views try-on results on the DeepFashion \cite{liu2016deepfashion} dataset. Given multiple reference views (left), our method generates try-on results for multiple target views of the same person.}
    \label{fig:supp_deepfashion_multi_target}
\end{figure*}

In this section, we present additional qualitative results for our ReliMVTON and compare it to previous methods on the single-view try-on and two-view try-on tasks. Furthermore, we provide the try-on results of our ReliMVTON trained in the multi-view settings on different target poses. The results highlight ReliMVTON's ability to capture high-frequency details and consistency when multiple target views are presented.
\begin{itemize}
    \item \cref{fig:supp_vitonhd} Qualitative results of our ReliMVTON on the VITON-HD dataset. Our method consistently produces more faithful garment transfers, particularly in preserving fine-grained textures, logos, and color accuracy (e.g., sequin patterns in row 2, text logos in rows 1 and 6).
    
    \item \cref{fig:supp_dresscode} Qualitative results of our ReliMVTON on the DressCode Upper-body dataset. Our method demonstrates better preservation of complex graphic details and logos (e.g., rows 1, 6, 7) while maintaining accurate color reproduction and natural body-garment alignment. In contrast, LaDI-VTON \cite{morelli2023ladi} frequently exhibits blurred textures and artifacts (e.g., rows 2, 6, 7), and CatVTON \cite{chong2024catvton} suffers from notable color shifts (e.g., rows 6, 8) and structural artifacts (e.g., rows 4, 5).
    
    \item \cref{fig:supp_deepfashion_two} Qualitative results of our method for the two-view try-on task on the DeepFashion dataset. Our method effectively leverages multi-view garment information to accurately reconstruct complex textures and back-view designs, such as color-block leather paneling (row 1), dense circular prints (row 2), Aztec geometric motifs (row 4), and fine-knit texture (row 8). In contrast, CAT-DM \cite{zeng2024cat} tends to distort fine-grained patterns, MV-VTON \cite{wang2025mv} suffers from visible artifacts, and RobustMVTON* \cite{zhang2025robust} struggles with detail preservation across complex multi-view garments.

    \item \cref{fig:supp_deepfashion_multi} Qualitative results of our method for the variable-number multi-view try-on task on the DeepFashion dataset. As more garment views are provided, ReliMVTON progressively incorporates complementary garment evidence and better reconstructs target-relevant details, such as the lace back panel and sheer shoulder region (row 1), front logo patterns that are absent from the back view (row 3), striped collar and sleeve trims (row 4), thin straps and button details (row 5), and neckline/armhole structures (row 6). These examples show that our reliability-guided aggregation effectively exploits additional views while avoiding severe artifacts from redundant or less relevant garment observations.
    
    \item \cref{fig:supp_deepfashion_multi_target} Try-on results of our ReliMVTON for different target views of the same person. Given multiple reference garment views, our method generates try-on results for multiple target views of the same person. Despite changes in pose and viewpoint, the synthesized garments remain consistent in appearance and structure, demonstrating the ability of the model to generalize across target viewpoints.
\end{itemize}

\section{Limitations and Future Work}
\label{sec:limitations}
While ReliMVTON demonstrates strong performance in both single-view and multi-view settings, several limitations remain. \\ 

\noindent \textbf{Dependence on Human Priors.} Our method is mask-based and relies on human priors such as DensePose maps, human keypoints, and human parsing results. Consequently, inaccuracies in these inputs may propagate to the final output and affect the synthesis quality, especially in the presence of occlusions or complex poses. Future work should explore mask-free methods to alleviate the dependence on these priors. \\

\noindent \textbf{Dataset Constraints on Multi-View Generalization.} While ReliMVTON is architecturally designed to handle an arbitrary number of reference views, its empirical generalization to significantly larger numbers of views (e.g., $\geq 6$) remains unverified. This limitation stems from the lack of large-scale multi-view garment datasets. The DeepFashion In-shop dataset provides at most five viewpoints per garment instance, with the majority of samples containing only three to four views (see \cref{fig:deepfashion_stats}). Future work should prioritize the construction of richer multi-view garment benchmarks with wider viewpoint diversity, denser angular coverage (e.g., 8–12 views spanning 360°), and more diverse garment categories. \\

\noindent \resubmit{\textbf{Valid-Reference Assumption}. ReliMVTON assumes the provided references depict the same garment, consistent with standard VTON settings. Robustness to arbitrary image corruption or distractor garments is outside the current scope and remains a limitation.} \\

\noindent \resubmit{\textbf{Per-View Reliability Estimation.} Reliability is estimated independently for each reference view conditioned on the target, which supports variable-size inputs and avoids pairwise interactions among reference views. As a consequence, the Reliability Net primarily captures target relevance rather than inter-view redundancy or complementarity. This limitation is reflected in the duplication analysis, where repeated views can still receive high reliability despite providing redundant information. Extending reliability estimation to model the marginal contribution of each view given the remaining references is an interesting direction for future work.}

\clearpage

\clearpage

\clearpage

\clearpage

\clearpage

\end{document}